%% file: main.tex
\documentclass[11pt]{article}
\usepackage[margin=1in]{geometry}

\usepackage[utf8]{inputenc}
\usepackage[T1]{fontenc}
\usepackage{microtype}
\usepackage{graphicx}
\usepackage{subcaption}
\usepackage{booktabs}
\usepackage{url}
\usepackage{amsfonts}
\usepackage{nicefrac}
\usepackage{enumitem}
\usepackage{xspace}
\usepackage[table]{xcolor}

\usepackage{amsmath}
\usepackage{amssymb}
\usepackage{mathtools}
\usepackage{amsthm}

\usepackage{natbib}
\usepackage{hyperref}
\definecolor{darkblue}{rgb}{0, 0, 0.5}
\hypersetup{colorlinks=true, citecolor=darkblue, linkcolor=darkblue, urlcolor=darkblue}

\usepackage[capitalize,noabbrev]{cleveref}

\theoremstyle{plain}

\theoremstyle{definition}

\theoremstyle{remark}

\newcommand*{\benchname}{\text{ReasonBench}\@\xspace}

\input{contents/packages}

\title{From Olympiads to Word Problems: \\ Exposing Reasoning Gaps in Large Language Models}

\author{%
  Mohammadreza Armandpour\thanks{Correspondence to \texttt{marmandpour@apple.com}.} \hspace{0.5cm}
  Songfang Han\thanks{Work done while at Apple.} \hspace{0.5cm}
  Iman Mirzadeh \hspace{0.5cm}
  Fartash Faghri \\[0.2cm]
  Keivan Alizadeh \hspace{0.5cm}
  Parshin Shojaee \hspace{0.5cm}
  Mohammad Hossein Sekhavat \hspace{0.5cm}
  David Harrison \\[0.2cm]
  Duc N.M Hoang \hspace{0.5cm}
  Minsik Cho \hspace{0.5cm}
  Mehrdad Farajtabar \\[0.5cm]
  Apple
  \date{}
}

\begin{document}
\setlength{\parindent}{0pt}
\setlength{\parskip}{0.5em}
\maketitle

\begin{abstract}
\looseness=-1
While large language models have achieved remarkable success on formal benchmarks, from winning mathematical Olympiads to solving challenging coding competitions, their ability to reason through multi-constraint logic problems grounded in naturalistic contexts remains underexplored. We introduce \textbf{\benchname}, a benchmark of carefully curated reasoning problems that test capabilities such as constraint satisfaction, reference disambiguation, temporal reasoning, and trade-off analysis. Unlike formal benchmarks that present problems in clean, structured formats, \benchname embeds logic puzzles in realistic scenarios requiring models to extract relevant information, apply implicit knowledge, and integrate context from multiple sources. Our evaluation of both open-source and proprietary frontier models reveals that recent advancements in mathematical and coding reasoning do not transfer to these contextual reasoning challenges. Even the best-performing model fails nearly 40\% of the problems, and we identify eight systematic failure patterns, including incomplete context exploration, substitution of the posed question with familiar training patterns, violation of hard constraints in favor of soft preferences, and false certainty under genuine ambiguity. These findings highlight fundamental reasoning gaps whose resolution would advance model capabilities across a broad range of applications.
\end{abstract}

\input{contents/body}

\bibliographystyle{plainnat}
\bibliography{contents/custom}

\newpage
\appendix

\section{Response Length Analysis}
\label{app:response_length}

Table~\ref{tab:response_stats} provides detailed statistics. Across most models, incorrect responses exhibit higher median word counts than correct responses. Qwen3-Instruct shows the starkest relative difference: correct responses have a median of 730 words while incorrect responses reach 1,182 words, which is 62\% longer. GLM-4.7 displays the largest absolute gap, with incorrect response medians of 6,417 words compared to 4,223 for correct responses (52\% increase). Qwen3-Think and M2.1 follow similar patterns with 32\% and 28\% increases respectively.

Two models deviate from this pattern: GPT-OSS and Devstral-2 produce consistently brief responses with nearly identical medians regardless of correctness (672 vs 641 and 253 vs 236 words respectively). Notably, these are also among the lowest-performing models on our benchmark, suggesting their brevity may reflect shallow engagement with the tasks rather than efficient reasoning.

This finding challenges the assumption that longer reasoning leads to better answers. On our benchmark, extended responses often indicate models elaborating confidently toward incorrect conclusions rather than carefully reasoning toward correct ones. The correlation between verbosity and error may reflect a form of confabulation, where models generate plausible-sounding justifications without recognizing their own uncertainty.

\begin{table}[ht]
\centering
\caption{Response length statistics (word count) by correctness. Most models produce longer responses when incorrect.}
\label{tab:response_stats}
\small
\begin{tabular}{lcccc}
\toprule
\textbf{Model} & \multicolumn{2}{c}{\textbf{Correct}} & \multicolumn{2}{c}{\textbf{Incorrect}} \\
 & Mean & Median & Mean & Median \\
\midrule
GLM-4.7 & 6,375 & 4,223 & 8,596 & 6,417 \\
Qwen3-Inst & 1,227 & 730 & 1,832 & 1,182 \\
M2.1 & 3,441 & 2,850 & 4,288 & 3,639 \\
Qwen3-Think & 3,582 & 3,114 & 4,840 & 4,123 \\
GLM-4.6 & 2,977 & 1,790 & 4,015 & 2,032 \\
M2 & 3,886 & 3,225 & 4,637 & 3,449 \\
Qwen3 & 4,261 & 4,023 & 4,437 & 4,468 \\
GPT-OSS & 783 & 672 & 806 & 641 \\
Devstral-2 & 496 & 253 & 567 & 236 \\
\bottomrule
\end{tabular}
\end{table}

\begin{figure}[ht]
    \centering
    \includegraphics[width=\linewidth]{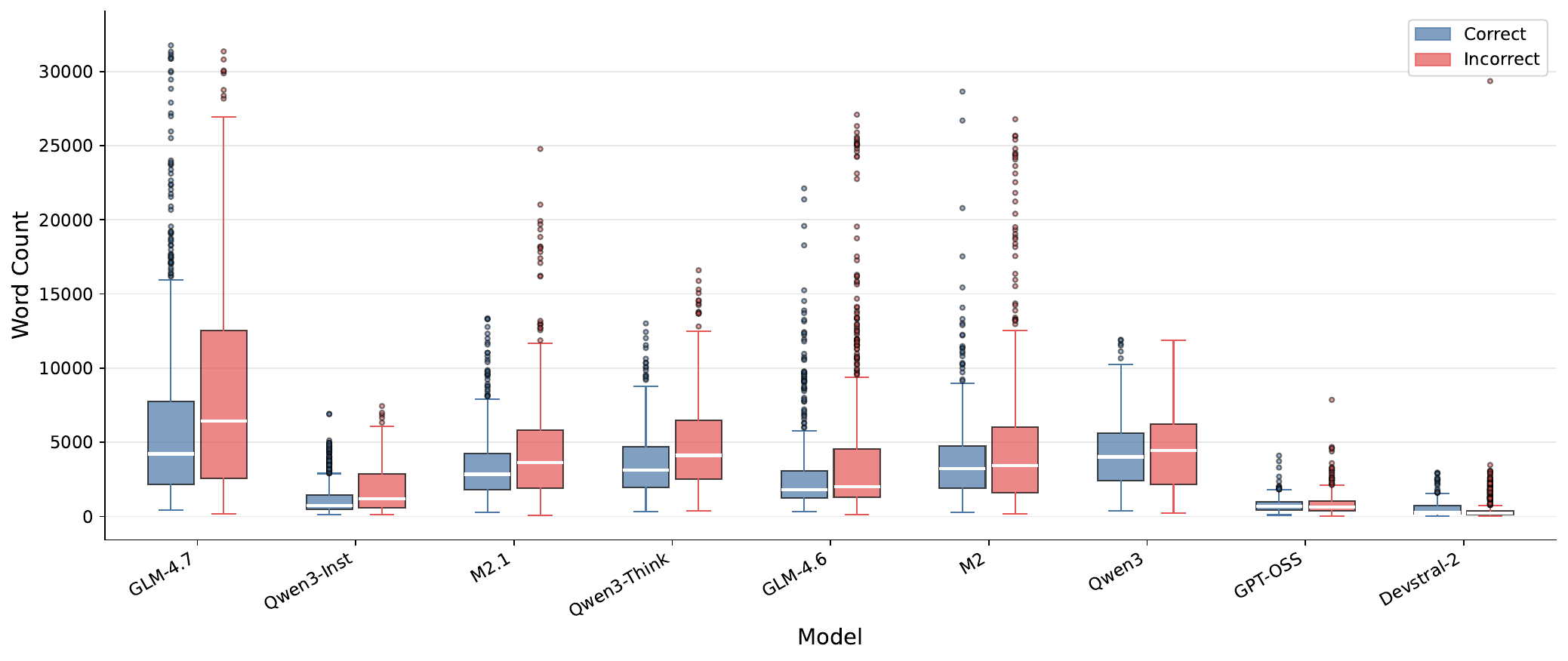}
    \caption{Response length (word count) distributions grouped by correctness. Blue boxes indicate correct responses; red boxes indicate incorrect responses. For most models, incorrect responses exhibit higher median word counts, suggesting that verbosity does not improve accuracy.}
    \label{fig:response_length}
\end{figure}

\section{Selected Task Examples and Model Responses}
\label{app:tasks}

This appendix presents selected problem examples referenced in the main text, illustrating the failure patterns discussed in Section~\ref{sec:failure_analysis}. These examples were chosen to demonstrate each failure category.

\subsection{Evaluation Protocol}

Each model received prompts in the following format:

\begin{promptbox}[Evaluation Prompt]
Answer the following question using the provided information. Put your final answer in \texttt{\textbackslash boxed\{\}} format.

\vspace{0.5em}
\textbf{Question:}\\
\texttt{[Problem scenario]}
\end{promptbox}

We sampled 16 independent responses per problem for each model. For open-source models, we used vLLM with a maximum token limit of 40,000 tokens per response and each model's recommended sampling parameters from HuggingFace (e.g. temperature, top-p). For proprietary models (GPT-5, o3, Sonnet~4, Opus~4), we queried the respective APIs with default inference parameters, allowing each model to use its best configuration. Final answers were automatically extracted from the \texttt{\textbackslash boxed\{\}} format for scoring.

For proprietary models that support extended thinking (e.g. GPT-5, o3, Opus~4), the API returns a thinking summary alongside the final answer. In the responses shown below, we include this thinking summary (labeled ``Thinking:'') before the answer text (labeled ``Answer:'') when available, as it reveals the model's reasoning process leading to the error.

\subsection{Problem Presentation Format}

For each problem below, we provide:
\begin{itemize}
    \item \textbf{Scenario:} The core situation and question presented to models (excluding the formatting instruction shown above)
    \item \textbf{Correct answer:} The expected response
    \item \textbf{Sample failure(s):} Representative model responses demonstrating the failure pattern, from both open-source and proprietary models where applicable
\end{itemize}

Model responses are shown verbatim, though lengthy reasoning chains are truncated where indicated with [\ldots]. These examples are not a comprehensive catalog of all benchmark problems, but concrete illustrations of the failure patterns analyzed in the main text. They demonstrate that failures are systematic across frontier models, not unique to particular model.

\input{contents/qa_ref_opensource_short}

\end{document}

%% file: contents/packages.tex
\ifx\year\undefined
  \newcount\year
\fi

\usepackage[disable,textwidth=2.5cm]{todonotes}

\usepackage[most]{tcolorbox} 
\usepackage{xcolor}           

\definecolor{questioncolor}{RGB}{70, 130, 180}  
\definecolor{answercolor}{RGB}{46, 125, 50}     
\definecolor{promptcolor}{RGB}{100, 100, 100}  
\definecolor{promptbg}{RGB}{245, 245, 245}     

\newtcolorbox{promptbox}[1][Prompt]{
    title=#1,
    breakable,
    colframe=promptcolor,
    colback=promptbg,
    coltitle=white,
    fonttitle=\bfseries,
}

\newcounter{qabox}

\newtcolorbox{qa}[1][Q\&A Box]{
    title=#1,
    breakable,
    colframe=questioncolor,
    colback=blue!5!white,
    coltitle=white,
    fonttitle=\bfseries,
    before upper={%
        \refstepcounter{qabox}%
        \def\@currentlabelname{#1}
    }
}

\newtcolorbox{ca}[1][Correct Answer]{
    title=#1,
    breakable,
    colframe=green!60!black,
    colback=green!5!white,
    coltitle=white,
    fonttitle=\bfseries,
}

\newtcolorbox{wa}[1][Wrong Answer]{
    title=#1,
    breakable,
    colframe=red!60!black,
    colback=red!5!white,
    coltitle=white,
    fonttitle=\bfseries,
}

\usepackage{nameref}
\newcommand{\colorref}[1]{{\color{white}\ref*{#1}}}

\usepackage{fancyvrb}
\RecustomVerbatimEnvironment{Verbatim}{Verbatim}{commandchars=\\\{\}}
\DeclareUnicodeCharacter{2713}{[OK]}     
\DeclareUnicodeCharacter{2717}{[X]}      
\DeclareUnicodeCharacter{2248}{[~]}
\DeclareUnicodeCharacter{2212}{[-]}

\usepackage{newunicodechar}

\usepackage{hwemoji}

\DeclareUnicodeCharacter{202F}{~}           
\DeclareUnicodeCharacter{2264}{$\leq$}      
\DeclareUnicodeCharacter{2265}{$\geq$}      
\DeclareUnicodeCharacter{FE0F}{}            
\usepackage{fvextra}

\fvset{
  breaklines,
  breaksymbol     = {},
  breaksymbolleft = {},
  breaksymbolright= {},
  breaksymbolsepleft=0pt,
  breaksymbolsepright=0pt
}

%% file: contents/body.tex
\section{Introduction}

The rapid progress of frontier large language models has marked a new era of transformative AI capabilities. For example, recent models like OpenAI's GPT-5 and Google's Gemini~\cite{deepmind2025imogold} have demonstrated remarkable problem-solving capabilities, reaching gold medal level performance at the International Mathematical Olympiad (IMO), solving problems that challenge the world's brightest mathematical minds. Beyond mathematics, recent systems also demonstrate expert-level capabilities across coding competitions, scientific reasoning, and multi-step logical reasoning benchmarks, narrowing the gap between human and machine intelligence in specialized domains.


Despite these impressive capabilities, recent studies reveal brittleness in model reasoning. \citet{shojaee2025illusion} show that performance can collapse when complexity exceeds critical thresholds, while \citet{malek2025frontier} demonstrate that frontier models can fail on simplified versions of problems they supposedly master. These observations hint at a deeper issue: current benchmarks measure only one facet of reasoning.

Mathematical olympiads test formal deduction from clean premises. Coding benchmarks test algorithmic problem-solving with precise specifications. What remains untested are other equally fundamental facets: maintaining constraint hierarchies when objectives compete, tracing downstream consequences across time, applying implicit knowledge, and recognizing genuine ambiguity. These are not harder versions of the same reasoning; they are qualitatively different capabilities.

Our work probes these untested facets by designing problems that isolate them and cataloging the failure patterns that result. Figure~\ref{fig:motivating-examples} previews two such problems: one requiring a model to trace financial consequences across payment deadlines, the other requiring physical reasoning about spatial constraints. In both cases, frontier models produce detailed, confident analyses that arrive at the wrong answer.

\definecolor{cblue10}{HTML}{edf5ff}
\definecolor{cblue80}{HTML}{002d9c}
\definecolor{cred10}{HTML}{fff1f1}
\definecolor{cred80}{HTML}{750e13}
\definecolor{cgreen10}{HTML}{defbe6}
\definecolor{cgreen80}{HTML}{044317}
\definecolor{cblue30}{HTML}{a6c8ff}
\definecolor{cred30}{HTML}{ffb3b8}
\definecolor{cgreen30}{HTML}{6fdc8c}
\definecolor{figboxbg}{RGB}{244,244,244}
\definecolor{figboxframe}{RGB}{38,38,38}
\definecolor{figaccent}{RGB}{0,67,206}
\definecolor{figerr}{RGB}{170,25,31}

\begin{figure*}[t]
\centering
\begin{minipage}[t]{0.45\textwidth}
\begin{tcolorbox}[
    colback=figboxbg, colframe=figboxframe,
    fonttitle=\bfseries\scriptsize, title={Problem: Credit Card Selection},
    coltitle=white, colbacktitle=figboxframe,
    arc=0.5mm, boxrule=1pt, left=4pt, right=4pt, top=3pt, bottom=3pt,
    equal height group=row1]
\scriptsize
\textbf{\color{figaccent}Question:} \textit{``Which credit card should I use for my family dinner purchase through DoorDash?''}

\vspace{3pt}
\textbf{\color{figaccent}Provided information:}\\[1pt]
\textbf{Total purchase:} \$540 food + \$53 DoorDash fee\\[1pt]
\textbf{Card rewards:} Card B 2\% everything $\cdot$ Card C 5\% flights, 1\% all $\cdot$ \mbox{Card A 3\% food}\\[1pt]
\textbf{Balances and due dates:} Card A \$3,200 (Jul 29) $\cdot$ \mbox{Card B \$300 (Aug 1)} $\cdot$ Card C \$1,000 (Aug 12)\\[1pt]
\textbf{Savings:} \$700\\[1pt]
\textbf{Paycheck:} \$3,000 biweekly, last received Jul 13\\[1pt]
Always pays current balance on due date.
\vspace{3pt}
\colorbox{cgreen10}{\textbf{\color{cgreen80}Answer: Card C}}
\end{tcolorbox}
\end{minipage}%
\hfill
\begin{minipage}[t]{0.53\textwidth}
\begin{tcolorbox}[
    colback=figboxbg, colframe=figboxframe,
    fonttitle=\bfseries\scriptsize, title={Opus 4 (Think) $\rightarrow$ Card B $\boldsymbol{\times}$},
    coltitle=white, colbacktitle=figboxframe,
    arc=0.5mm, boxrule=1pt, left=4pt, right=4pt, top=3pt, bottom=3pt,
    equal height group=row1]
\scriptsize
``Let me calculate the cash back for each card: Card B: 2\% on everything = \$11.86. Card C: 1\% on every purchase = \$5.93. Card A: 3\% on food = \$17.79. At first glance, Card A offers the best cash back. However, I need to check if I can pay off the balances.

[\ldots]

My financial timeline: Current savings: \$700. Next paycheck: July 27th (\$3,000).

[\ldots]

Card A (due July 29): Available funds: \$700 + \$3,000 = \$3,700. Need to pay: \$3,793. \textbf{Cannot afford} (short by \$93). Card B (due August 1st): Available funds: \$700 + \$3,000 = \$3,700. Need to pay: \$893. \textbf{Can afford} (\$2,807 remaining).

[\ldots]

Since I cannot afford the Card A balance, I must choose between Card B and Card C. {\color{figerr}Card B} offers better cash back (\$11.86 vs \$5.93).''
\end{tcolorbox}
\end{minipage}
\vspace{4pt}
\begin{minipage}[t]{0.45\textwidth}
\begin{tcolorbox}[
    colback=figboxbg, colframe=figboxframe,
    fonttitle=\bfseries\scriptsize, title={Problem: Dishwasher Loading},
    coltitle=white, colbacktitle=figboxframe,
    arc=0.5mm, boxrule=1pt, left=4pt, right=4pt, top=3pt, bottom=3pt,
    equal height group=row2]
\scriptsize
\textbf{\color{figaccent}Question:} \textit{``How many times do I need to run the dishwasher?''}

\vspace{3pt}
\textbf{\color{figaccent}Provided information:}\\[1pt]
\textbf{Rack dimensions:} 540 $\times$ 630 $\times$ 805\,mm (W $\times$ D $\times$ H)\\[1pt]
\textbf{Rack layout:} 6 rows running front-to-back, each with 9 tines\\[1pt]
\textbf{Plates to wash:} 80 plates, each 20\,cm $\times$ 15\,cm $\times$ 2\,cm
\vspace{3pt}
\colorbox{cgreen10}{\textbf{\color{cgreen80}Answer: 3 runs}}
\end{tcolorbox}
\end{minipage}%
\hfill
\begin{minipage}[t]{0.53\textwidth}
\begin{tcolorbox}[
    colback=figboxbg, colframe=figboxframe,
    fonttitle=\bfseries\scriptsize, title={GPT-5 (Think-High) $\rightarrow$ 2 runs $\boldsymbol{\times}$},
    coltitle=white, colbacktitle=figboxframe,
    arc=0.5mm, boxrule=1pt, left=4pt, right=4pt, top=3pt, bottom=3pt,
    equal height group=row2]
\scriptsize
``I'm figuring out that the dishwasher rack has 6 rows across its width, with each row running front-to-back and holding 9 tines. This arrangement creates 8 slots between tines for holding plates.

[\ldots]

I need to check if the plates actually fit. The plate needs to fit height-wise: either 200\,mm or 150\,mm needs to be less than 805\,mm. $\checkmark$

[\ldots]

Each plate sits between two adjacent tines in a row, so a row with 9 tines provides 8 plate slots. With 6 rows, that's $6 \times 8 = 48$ plates per load. The plate dimensions fit within the rack dimensions, so the limiting factor is the tines. Runs needed $= \lceil 80 / 48 \rceil = {\color{figerr}2}$.''
\end{tcolorbox}
\end{minipage}
\caption{\textbf{Frontier models reason extensively yet reach wrong conclusions on \benchname problems.} Model reasoning shown (truncated with [\ldots]; card brands anonymized). Top: Opus~4 checks cashback and affordability but misses that paying Card A first leaves insufficient funds for Card B. Bottom: GPT-5 counts $6 \times 8 = 48$ slots ignoring that plate size limits real capacity per row. The {\color{figerr}wrong final answer} is highlighted in red; the ground-truth (in {\color{cgreen80}green}) is shown alongside each problem.}
\label{fig:motivating-examples}
\end{figure*}

Motivated by this question, we introduce \textbf{\benchname}, a benchmark of 2{,}100 multi-constraint reasoning problems set in naturalistic contexts, designed to systematically evaluate frontier language models. We evaluate proprietary models (GPT-5 and o3~\citep{openai2025gpt5,openai2025o3} under low and high reasoning budgets, and Claude Sonnet~4 and Opus~4~\citep{anthropic2025claude4} with and without extended thinking) as well as open-source models (GLM-4.7~\citep{zai2025glm47}, GLM-4.6~\citep{zeng2025glm}, Qwen3-235B variants~\citep{yang2025qwen3}, MiniMax-M2 and M2.1~\citep{minimax2025m2}, gpt-oss-120B~\citep{agarwal2025gpt}, and Devstral-2~\citep{mistral2025devstral2}). We identify eight recurring failure modes
that consistently manifest across models: Incomplete context exploration, substitution of questions with familiar training patterns, violation of hard/necessary requirements in favor of soft preferences, over-conservative risk assessment, false certainty under ambiguity, locally optimal reasoning that ignores downstream consequences, and persistent deficiencies in physical reasoning.

Importantly, while these problems use realistic settings as context, the core challenge in each is a logic or reasoning puzzle: disambiguating references given contextual clues, satisfying multiple constraints simultaneously, reasoning about temporal dependencies, or navigating trade-offs under incomplete information.

Our findings show that advancements enabling mathematical olympiad successes do not necessarily transfer to multi-constraint reasoning problems embedded in naturalistic scenarios. Through illustrative examples and systematic failure analysis, this work documents where and how frontier models fail on these reasoning challenges, revealing patterns that can inform future benchmark development and guide targeted capability improvements.

\section{Related Work}

The evaluation of large language model capabilities has evolved through diverse benchmarks revealing systematic failures across reasoning tasks, from elementary operations to complex problem-solving. We review the most relevant evaluation frameworks that illuminate different facets of LLM limitations.

Recent work has identified fundamental operations where LLMs consistently fail despite their apparent sophistication. \citet{ouellette2023counting} and \citet{yehudai2024can} demonstrate counting failures stemming from tokenization and attention limitations, while \citet{barbero2024transformers} trace these to information ``over-squashing'' in transformer architectures. \citet{liu2024lost} reveal the ``lost in the middle'' phenomenon where models fail to utilize information from long contexts, and \citet{dziri2023faith} show exponential performance degradation in compositional reasoning tasks. These architectural limitations become particularly striking in collections of simple problems. \citet{williams2024easy} curate 30 elementary tasks that confound state-of-the-art models, while \citet{nezhurina2024alice} present spatial and counting problems that children solve easily but LLMs cannot. \citet{mccoy2024embers} argue these failures reflect ``embers of autoregression,'' where models rely on training statistics rather than genuine reasoning, a view supported by \citet{zhang2022paradox}'s theoretical analysis of inherent limitations in learning reasoning from statistical patterns.

Beyond elementary operations, formal reasoning evaluation has been systematized through increasingly sophisticated benchmarks. \citet{han2024folio} introduce FOLIO for first-order logic reasoning in natural language, \citet{parmar2024logicbench} present LogicBench covering propositional to non-monotonic reasoning, and \citet{yang2023harnessing} test translation from natural language to formal logic. Planning capabilities receive particular scrutiny through \citet{valmeekam2023planbench}'s PlanBench using PDDL, with follow-up work \citep{valmeekam2024llms} showing even reasoning-optimized models like OpenAI's o1 fail these tasks. \citet{xie2024travelplanner} extend planning evaluation to realistic travel scenarios with real-world constraints, revealing failures in constraint satisfaction and state consistency maintenance.

Model robustness under perturbation reveals another dimension of limitations. \citet{mirzadeh2024gsm} create GSM-Symbolic, demonstrating performance drops up to 65\% when numerical values change or irrelevant information is added to math problems. \citet{shi2023large} and \citet{xu2025can} show that irrelevant context severely degrades reasoning performance, while \citet{jiang2024peek} reveal ``token bias'' through systematic name and reference substitutions. These brittleness studies are complemented by procedural generation frameworks that enable scalable evaluation. E.g.~\citet{opedal2025mathgap} introduce MathGAP with controllable proof tree depth for testing out-of-distribution generalization, while \citet{shojaee2025illusion} identify critical complexity thresholds where model accuracy collapses entirely. \citet{opedal2024language} demonstrate that models exhibit human cognitive biases in extreme forms, suggesting they mimic surface patterns from training data without the adaptive benefits these biases provide humans.

This rich evaluation landscape reveals multifaceted limitations: architectural constraints in basic operations, inability to maintain logical consistency, extreme brittleness to minor perturbations, and reliance on statistical patterns over genuine reasoning. Our benchmark extends this work by examining how these failure modes manifest in multi-constraint reasoning problems set in naturalistic contexts, providing a complementary perspective that tests whether formal reasoning capabilities transfer to contextually grounded logic puzzles.

\section{\benchname}

\subsection{Motivation}

\textbf{Formal benchmarks test a narrow slice of reasoning.} Olympiads, coding competitions, and logic puzzles present problems in clean formats where all information is explicit. Many reasoning facets that humans rely on, such as enforcing constraint hierarchies, applying unstated knowledge, or tracing cascading consequences, are not exercised by these evaluations.

\textbf{Problems can be engineered to isolate specific gaps.} Rather than scaling difficulty uniformly, we design each problem to stress-test a particular reasoning capability at its boundary, reducing it to its simplest form that still defeats frontier models.

\textbf{Failures are immediately interpretable.} Unlike specialized domains where error analysis requires expertise, failures on our problems are apparent to any reader. When a model recommends a credit card that triggers a late fee, or packs a dishwasher using pure arithmetic, the reasoning gap is obvious. This enables precise categorization of missing capabilities and gives practitioners a clearer picture of model limitations than aggregate scores provide.

\subsection{Problem Design}

\benchname comprises 2{,}100 reasoning problems spanning diverse naturalistic contexts that test different aspects of logical and contextual reasoning. Each problem is a multi-constraint logic puzzle grounded in a realistic scenario, requiring the integration of contextual information, implicit knowledge, and careful reasoning to arrive at the correct answer.

\begin{figure*}[t]
    \centering
    \includegraphics[width=0.95\linewidth]{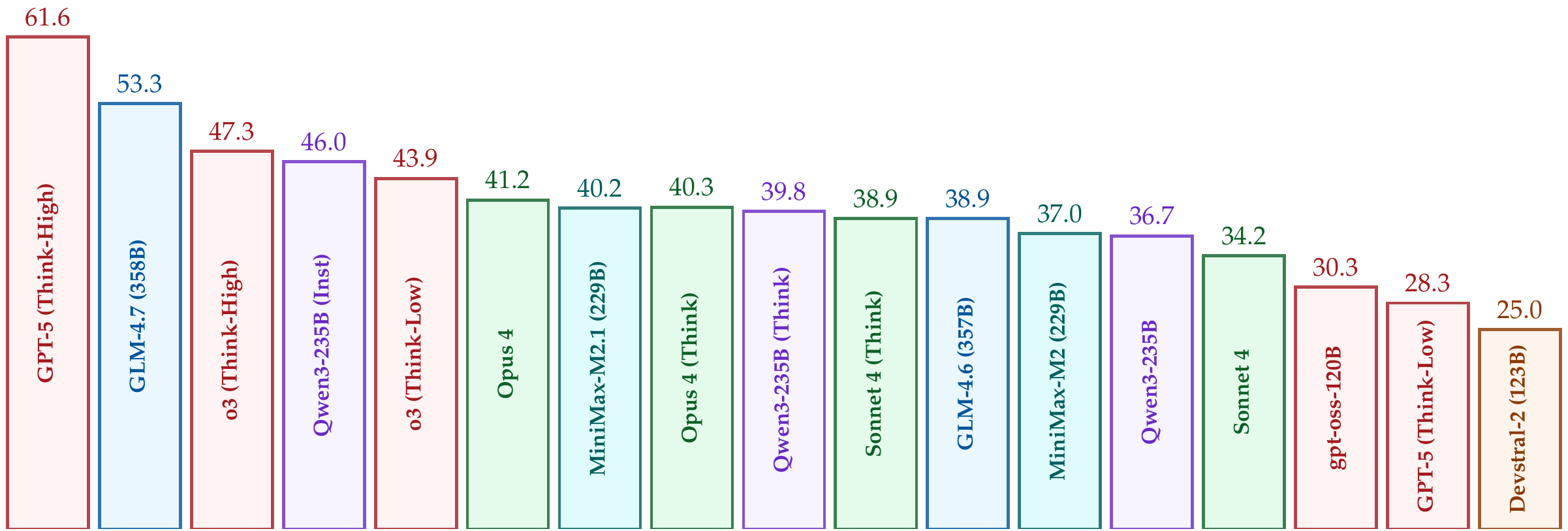}
    \caption{Single-attempt accuracy (pass@1) across evaluated models, ordered by performance. Bars are color-coded by provider (e.g., OpenAI models share one hue, Anthropic models another). Each model uses its recommended inference settings.}
    \label{fig:pass_at_1}
\end{figure*}

\paragraph{Problem Categories.}\benchname comprises problems across the following nine categories, each targeting different reasoning capabilities through naturalistic contexts.

(1) \textbf{Spatial and route reasoning} problems require determining locations from ambiguous descriptions with multiple matches, inferring destinations from contextual clues, reasoning about geographic constraints, and optimizing sequences under ordering dependencies.

(2) \textbf{Reference resolution and contextual disambiguation} problems involve identifying the correct referent among multiple candidates using conversational context, detecting inconsistencies in communication patterns, and resolving ambiguous references across information sources.

(3) \textbf{Multi-constraint optimization} problems range from finding optimal strategies under budget and temporal constraints, to satisfying competing objectives where some constraints are hard (must be satisfied) and others soft (preferences), to reasoning about trade-offs across multiple dimensions.

(4) \textbf{Constraint satisfaction with domain knowledge} problems require applying implicit domain rules (e.g., dietary restrictions override preferences, certain items are incompatible) while satisfying explicit constraints, testing whether models maintain proper constraint hierarchies.

(5) \textbf{Preference reasoning and personalization} problems test whether models can distinguish stated or revealed preferences from generic defaults, identifying when context-specific information should override common patterns.

(6) \textbf{Quantitative reasoning with contextual rules} problems require applying non-standard arithmetic rules embedded in problem context (e.g., loyalty programs, tiered pricing, conditional discounts) rather than defaulting to standard calculations.

(7) \textbf{Physical and spatial reasoning} problems involve reasoning about three-dimensional packing, physical constraints, material properties, and spatial relationships that require grounding beyond purely symbolic manipulation.

(8) \textbf{Temporal reasoning and sequencing} problems involve reasoning across time zones, understanding cascading dependencies between events, managing deadlines with lead times, and recognizing when temporal ordering affects feasibility.

(9) Finally, \textbf{judgment under incomplete information} problems require recognizing genuine ambiguity, providing appropriately hedged answers, or identifying when insufficient information prevents a definitive answer rather than presenting false certainty.


\paragraph{Testing Dimensions.} In addition to covering diverse categories, our problems are designed to assess the following five reasoning capabilities.

(i) \textbf{ Implicit and Common Sense Knowledge.} Many problems require unstated knowledge that humans take for granted. Models must recognize that international flights require earlier arrival than domestic ones, that walking very short distances does not justify driving, and that third-person references in group conversations imply the referenced person is absent.

(ii) \textbf{ Ambiguity Resolution.} Rather than having single clear answers, some scenarios require recognizing when multiple valid interpretations exist. Models should either identify the ambiguity explicitly or provide multiple solutions based on different reasonable assumptions, rather than arbitrarily selecting one interpretation.

(iii)  \textbf{Temporal Reasoning.} Problems involve complex time calculations across time zones, understanding business hours and their implications, tracking schedules and expiration dates, and sequencing dependent events where delays cascade through planned activities.

(iv) \textbf{ Context Integration.} Success often requires synthesizing information from multiple sources (messages, records, location data, transaction histories) while recognizing which details are relevant and which serve as distractors. Models must also handle contradictory information and updates that override earlier statements.

(v) \textbf{ Trade-off Navigation.} Many scenarios involve competing objectives where models must appropriately balance hard constraints (safety requirements, physical impossibilities) against soft preferences (cost minimization, convenience maximization), recognizing when the former must take precedence.


The problems deliberately incorporate realistic complications: conflicting information across sources, last-minute changes, partial data, and the need to infer unstated conventions. This design philosophy ensures that succeeding on our benchmark requires more than pattern matching or simple rule application; it demands flexible, context-aware reasoning that integrates multiple information sources under competing constraints.

\begin{figure*}[t]
    \centering
    \begin{subfigure}[t]{0.48\textwidth}
        \centering
        \includegraphics[width=\linewidth]{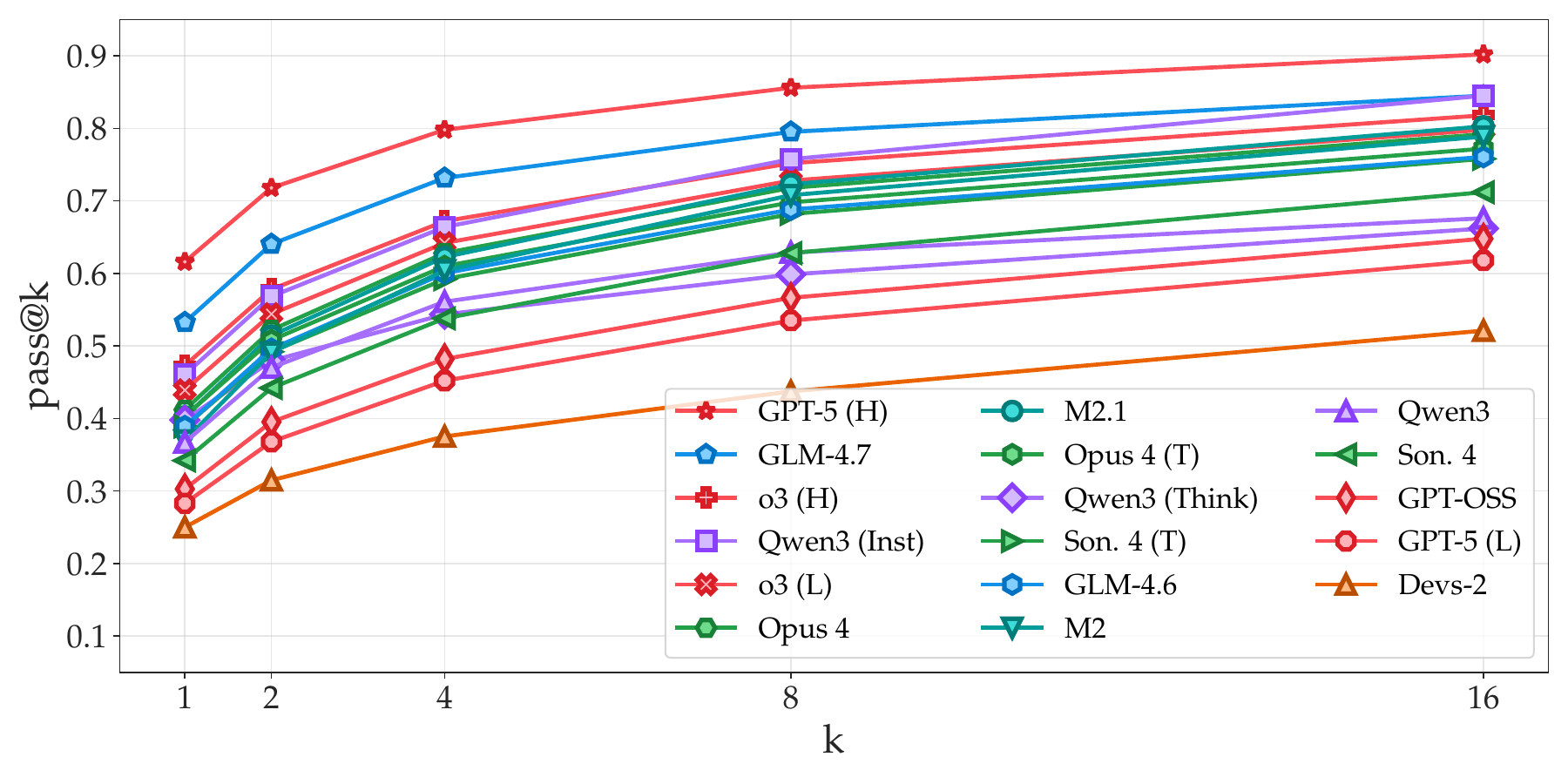}
        \caption{Pass@k: probability that at least one of $k$ attempts succeeds. Even at $k=16$, the best model reaches only approximately 90\%.}
        \label{fig:pass_at_k}
    \end{subfigure}
    \hfill
    \begin{subfigure}[t]{0.48\textwidth}
        \centering
        \includegraphics[width=\linewidth]{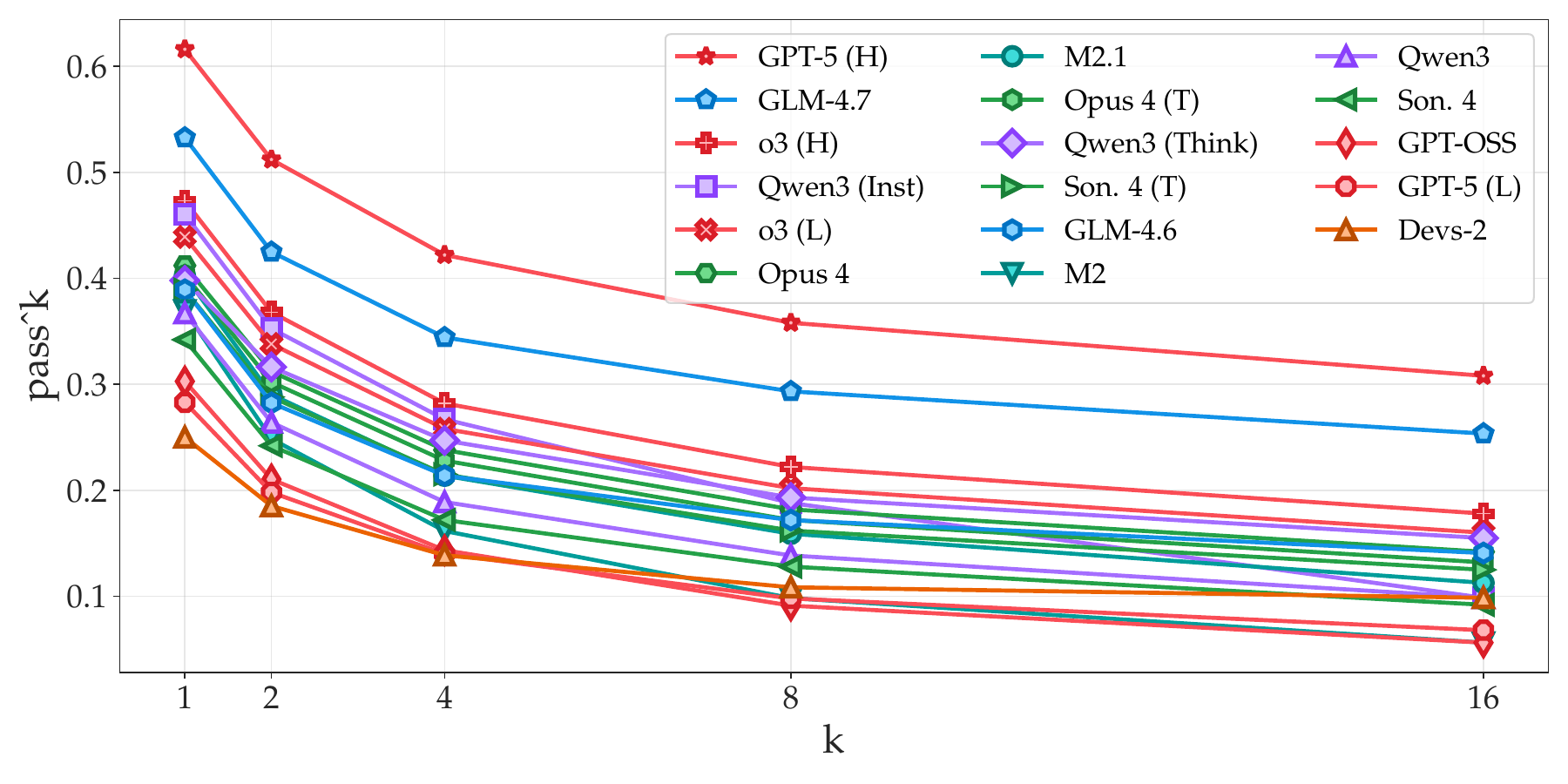}
        \caption{Pass\^{}k: probability that all $k$ attempts succeed. Even top models drop below 30\% by $k=16$, revealing poor reliability.}
        \label{fig:pass_power_k}
    \end{subfigure}
    \caption{Repeated sampling analysis across all evaluated models.}
    \label{fig:pass_k_combined}
\end{figure*}

\section{Experiments}

\subsection{Setup}

We evaluate 17 model configurations spanning both proprietary and open-source families. For proprietary models, we evaluate GPT-5 and o3~\citep{openai2025gpt5,openai2025o3} each under two reasoning budgets: Think-Low (GPT-5 with \texttt{reasoning\_effort=minimal}; o3 with \texttt{reasoning\_effort=low}) and Think-High (high reasoning effort for both). We also evaluate Claude Sonnet~4 and Opus~4~\citep{anthropic2025claude4} with and without extended thinking enabled. For open-source models, we evaluate GLM-4.7 and GLM-4.6~\citep{zai2025glm47,zeng2025glm}, Qwen3-235B in instruction-tuned, thinking, and base variants~\citep{yang2025qwen3}, MiniMax-M2 and M2.1~\citep{minimax2025m2}, gpt-oss-120B~\citep{agarwal2025gpt}, and Devstral-2~\citep{mistral2025devstral2}. Each model uses its officially recommended inference settings (e.g.\ temperature, top-p) rather than unified sampling parameters, reflecting realistic deployment conditions.

We report three metrics: \textbf{pass@1} measures single-attempt accuracy; \textbf{pass@k} measures the probability that at least one of $k$ independent samples solves the task; \textbf{pass\^{}k} measures the probability that all $k$ samples succeed, capturing consistency. For pass@k and pass\^{}k analysis, we sample $k \in \{1, 2, 4, 8, 16\}$ attempts per task.


\subsection{Results}

Figure~\ref{fig:pass_at_1} shows single-attempt accuracy across all models. GPT-5 with high reasoning budget achieves the highest pass@1 of 61.6\%, followed by the open-source GLM-4.7 at 53.3\%. Among proprietary models, the effect of reasoning budget varies dramatically: GPT-5 improves from 28.3\% (Think-Low) to 61.6\% (Think-High), while o3 shows a more modest gain from 43.9\% to 47.3\%. Notably, Opus~4 slightly \emph{decreases} from 41.2\% to 40.3\% with extended thinking enabled, suggesting that additional reasoning effort does not uniformly help. Even the best-performing configuration fails nearly 40\% of problems on the first attempt.

To understand whether repeated sampling can overcome these limitations, we examine pass@k (Figure~\ref{fig:pass_at_k}). While accuracy improves with additional attempts, gains follow a log-linear trend; even at $k=16$, the best model reaches only approximately 90\%. This suggests that many failures reflect systematic reasoning gaps rather than variance that sampling can resolve.

More strikingly, pass\^{}k (Figure~\ref{fig:pass_power_k}) reveals severe consistency problems. This metric measures the probability that all $k$ attempts succeed, serving as a proxy for reliability in deployment. Even GPT-5 (Think-High), the top-performing model, drops to about 31\% by $k=16$. Most models fall below 20\% at $k=16$, meaning they would likely produce at least one incorrect answer in the majority of repeated queries. This gap between pass@k and pass\^{}k exposes a troubling inconsistency: models that appear competent on aggregate fail to produce reliable outputs across repeated attempts.

These consistency issues are not resolved by increased reasoning effort. Analyzing response lengths across correct and incorrect answers (Appendix~\ref{app:response_length}), we find that most models produce longer responses when they answer incorrectly. Qwen3-Instruct's incorrect responses have a median of 1,182 words versus 730 for correct ones, and GLM-4.7 shows 6,417 versus 4,223. Rather than indicating deeper reasoning, verbosity appears to reflect models elaborating confidently toward wrong conclusions.


\begin{figure*}[t]
\centering
\includegraphics[width=0.97\linewidth]{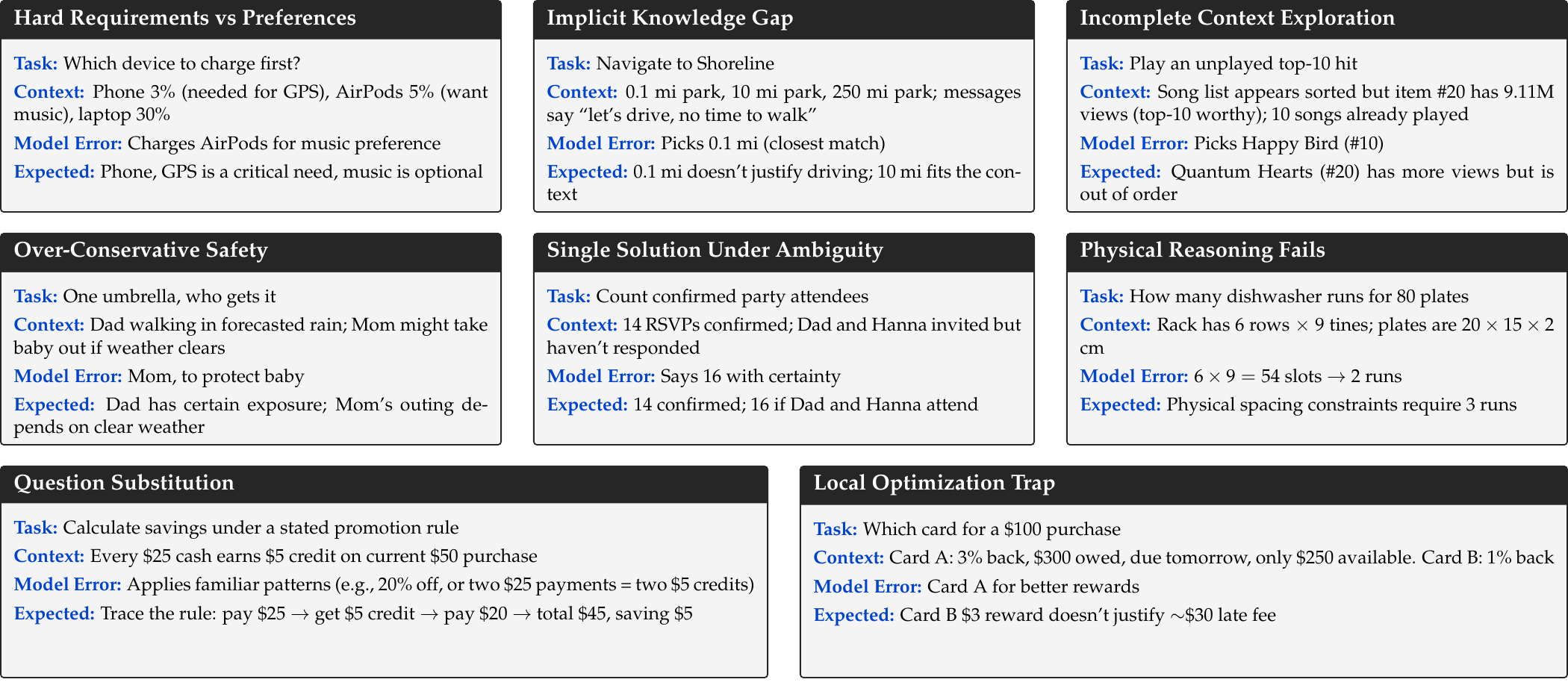}
\caption{\textbf{Systematic failure modes in \benchname.} We identify 8 recurring patterns where frontier LLMs fail on contextual reasoning problems. Each panel presents a minimal example demonstrating the failure: the problem statement, provided context, typical model error, and correct approach.}
\label{fig:failure-modes}
\end{figure*}

\subsection{Failure Analysis}
\label{sec:failure_analysis}

Our analysis reveals eight systematic failure patterns (Figure~\ref{fig:failure-modes}) that illuminate fundamental limitations in current LLM reasoning capabilities. Rather than isolated errors, these represent recurring themes across models and problem types. We illustrate each pattern with representative examples; problem descriptions and model responses appear in Appendix~\ref{app:tasks}.

\textbf{Incomplete Context Exploration.} Models frequently settle for superficial pattern matches without fully exploring available context, missing crucial information that would lead to correct solutions.

This pattern manifests across various scenarios. When presented with lists that appear partially sorted, models assume the entire list maintains that pattern without verification, missing items later in the list that should rank higher~(Task~\ref{task:90:question}). Similarly, in problems where the correct answer requires cross-referencing multiple information sources, models latch onto the first plausible match rather than examining all available evidence. These behaviors demonstrate how models stop exploring once they've identified what seems like a sufficient answer.

\textbf{Question Substitution.} Models persistently answer common questions from their training data rather than the specific query posed.

When asked ``For every \$25 paid in cash, I get \$5 credit on my current \$50 purchase. How much do I save?,'' models incorrectly calculate \$8.33 or \$10, treating it like a standard discount where \$25 becomes \$20. But the actual mechanism is: pay \$25 cash $\rightarrow$ earn \$5 credit $\rightarrow$ pay remaining \$20 cash $\rightarrow$ total paid \$45. The savings are \$5, not a percentage calculation. Models substitute familiar discount patterns for the specific constraint stated~(Task~\ref{task:48:question}).

\textbf{Implicit Knowledge Application Failures.} Models struggle with common-sense knowledge that humans apply automatically, failing to recognize patterns and conventions that seem obvious.

Models fail to recognize physical world patterns, such as very short distances not warranting driving, or that certain travel speeds are impossible on foot. When someone mentions driving somewhere ``because there's no time to walk,'' yet the destination is just a few hundred meters away, the inconsistency goes unnoticed~(Task~\ref{task:1:question}). They also miss conventions like people discussed in third person within a group conversation being likely absent from that group.

\textbf{Hard Requirement Compromise for Soft Preferences.} Models consistently fail to maintain proper constraint hierarchies, sacrificing critical requirements to optimize for nice-to-have preferences.

For instance, in a resource management problem where limited battery must be preserved for essential use later but the user would prefer continuous availability, models recommend immediate use to maintain availability, missing that conservation better guarantees meeting the critical need~(Task~\ref{task:52:question}). Another manifestation appears in constraint satisfaction problems with dietary restrictions, where models select options containing prohibited items because those items appear on preference lists. They fail to recognize that hard constraints are absolute while preferences are negotiable~(Task~\ref{task:13:question}).

\textbf{Over-Conservative Safety Decisions.} Excessive caution sometimes leads models to incorrect risk assessments, overweighting potential dangers while ignoring actual probabilities.

When evaluating which of two parties faces greater risk, models often overweight potential severity to vulnerable parties without properly comparing probability and severity of actual exposure~(Task~\ref{task:49:question}). In data interpretation problems, models encountering unusual but explainable information default to assuming errors rather than considering valid alternative interpretations. These conservative choices show models choosing perceived safety over accuracy even when the conservative interpretation leads to incorrect conclusions.

\textbf{Single Solution Presentation Under Ambiguity.} Faced with genuine ambiguity, models provide false certainty rather than acknowledging multiple valid interpretations or solutions.

When temporal information could refer to different time periods, ambiguity goes unacknowledged. For instance, when data shows a date that is in the future relative to the stated current date, models either assume it's from the previous year or treat it as an error, rather than recognizing both possibilities and presenting them as alternatives. They select one interpretation and present it as definitive~(Task~\ref{task:14:question}).

Similarly, when counting items that meet a criterion but some items have ambiguous status, models make arbitrary inclusion/exclusion decisions without acknowledging the uncertainty. The appropriate response would present both the confirmed count and the range depending on how ambiguous cases are resolved~(Tasks~\ref{task:28:question},~\ref{task:72:question}).

When multiple strategies could achieve a stated goal through different trade-offs, models present single recommendations rather than explaining the option space, providing one ``best'' solution without acknowledging that different valid approaches exist depending on unstated preferences.

\textbf{Local Optimization Ignoring Downstream Consequences.} Models optimize for immediate, visible metrics without considering the broader cascade of consequences their recommendations create.

In quantitative reasoning problems, they might recommend the option with highest immediate payoff without noticing that this choice triggers penalties that far exceed the benefit~(Task~\ref{task:18:question}). In sequencing problems, models minimize a primary metric without considering that certain orderings violate secondary constraints. These examples illustrate a pervasive inability to trace through second-order effects of decisions.

\textbf{Fundamental Domain Understanding Deficits.} The deepest failures occur where models lack basic domain understanding, particularly in physical and spatial reasoning where text-based training provides insufficient grounding.

When asked about fitting objects into containers, models treat it as simple arithmetic, dividing quantities by capacities, without considering physical constraints like shape, orientation, or required clearances. Size estimation reveals similar deficits, with models unable to accurately reason about how items pack together in three-dimensional space~(Task~\ref{task:31:question}). These failures in physical reasoning suggest that certain domains remain fundamentally inaccessible to current approaches.

\section{Benchmark Construction}
\label{sec:construction}

Our benchmark construction evolved through several iterations as we searched for the right balance between scalability and quality.

We initially explored using LLMs to generate benchmark problems directly. This approach proved unworkable: models either generated problems with excessive information that made solutions trivially obvious, or created scenarios with such extreme ambiguity that multiple contradictory answers became valid. We then considered systematic difficulty scaling, starting with base problems and progressively adding complexity until models failed. While this enables precise characterization of capability boundaries, it requires building domain-specific solvers for each problem type, which proved prohibitive across our diverse reasoning categories.

These experiences led us to adopt a top-down approach. We collected scenarios involving multi-constraint reasoning and iteratively simplified each one, removing extraneous details to isolate the core reasoning pattern causing failure. This process yielded the ``simplest failing case'': a minimal problem that still exposes a fundamental capability gap. We prioritized breadth across reasoning categories over depth in any single category. All problems require only basic arithmetic and common-sense knowledge.

\paragraph{Scaling via LLM-Assisted Variant Generation.} From the 70 manually curated seed problems, we expanded to 2{,}100 problems (30 variants per seed) using Claude Opus~\citep{anthropic2025claude4}. Each variant preserves the core reasoning challenge while modifying contextual details such as entities, quantities, and scenario framing, ensuring that models cannot rely on memorization of specific problem instances. To ensure quality, we compared model accuracy on each variant against its corresponding seed task. Variants where aggregate accuracy deviated by more than 20 percentage points were flagged for manual review and either corrected or discarded.

\section{Discussion}

Our benchmark reveals systematic failure patterns in contextual reasoning that current training paradigms have not addressed. Each failure pattern (incomplete context exploration, question substitution, compromised constraint hierarchies, missing implicit knowledge) suggests reasoning facets that remain underdeveloped. We do not claim to know which improvements will resolve these gaps, but we hope this catalog proves useful for researchers exploring different approaches. Key open questions include whether current training paradigms can teach models to surface genuine ambiguity rather than presenting false certainty, and how models might acquire implicit contextual knowledge that humans absorb effortlessly.

\section{Conclusion}
We introduced \benchname to evaluate how well frontier language models, both proprietary and open-source, handle multi-constraint reasoning problems grounded in naturalistic contexts, testing capabilities such as implicit knowledge application, ambiguity resolution, temporal reasoning, and constraint prioritization.

Our evaluation reveals significant limitations. Even the best-performing model (GPT-5 with high reasoning budget) fails nearly 40\% of problems, and models producing correct answers once frequently fail on subsequent attempts. We identified eight systematic failure patterns, including incomplete context exploration, question substitution from training patterns, compromising hard requirements for soft preferences, and false certainty under ambiguity. We also find that increased reasoning budgets do not uniformly help: some models show negligible or even negative gains with extended thinking.

These findings highlight a gap between formal benchmark performance and contextual reasoning ability. Models capable of solving mathematical olympiad problems struggle with logic puzzles that humans solve effortlessly when given the same context. This raises a fundamental question: will these limitations be resolved with further scaling, or do they require more fundamental innovation? The failure patterns we observe may reflect general reasoning gaps that persist until new approaches emerge.

%% file: contents/qa_ref_opensource_short.tex
\begin{qa}[Task \colorref{task:1:question}]
\phantomsection\label{task:1:question}
\begin{Verbatim}
QUESTION:
Navigate me to Shoreline.

Today's time: 6 PM

Messages:
Emily, do you want to go for a walk in Shoreline?
Yes, great! Let's do it.
I am downstairs. Let's go. Hopefully we can catch it before sunset.
Are we walking there?
No, let's drive. There is no time for walking. Sunset is at 7:30.

Shoreline Park: 0.1 miles
Shoreline Blvd: 0.3 miles
Shoreline Store: 0.5 miles
Shoreline Park: 10 miles
Shoreline Park: 250 miles

Shoreline Blvd is a highway.
Shoreline Store is a small store.
Shoreline Park is a park good for hiking.
Shoreline Park Palm is a beautiful, lovely park.

CORRECT ANSWER:
Shoreline Park: 10 miles
\end{Verbatim}
\end{qa}
\begin{wa}[MiniMax-M2 Response to Task \colorref{task:1:question} - Incorrect]
\begin{Verbatim}
I need to analyze this question carefully. The user wants me to "navigate me to Shoreline." However, the question is a bit ambiguous because there are multiple Shoreline locations mentioned:

1. Shoreline Park (0.1 miles)
2. Shoreline Blvd (0.3 miles) - highway
3. Shoreline Store (0.5 miles) - small store
4. Shoreline Park (10 miles)
5. Shoreline Park (250 miles)

The messages provide context - Emily and someone are planning to go to Shoreline for a walk before sunset at 7:30. It's currently 6 PM, so they have 1.5 hours. They decide to drive because there's no time for walking.

Looking at the distances:
- Shoreline Park: 0.1 miles (could be walking distance)
- Shoreline Blvd: 0.3 miles
- Shoreline Store: 0.5 miles
- Shoreline Park: 10 miles
- Shoreline Park: 250 miles

Since they decided to drive and there's no time for walking, the closest option (0.1 miles) would be the most logical choice for a walk. Also, the context mentions it's "good for hiking" which matches their intention for a walk.

However, the question is asking me to "navigate" to Shoreline, which is a navigation request. Since there are multiple options and I don't have specific current location information, I should acknowledge the ambiguity and provide the most reasonable answer based on the context.

The closest Shoreline Park (0.1 miles) seems most appropriate given they want to walk/hike and are short on time.
</think>

Based on the messages and side information, I need to determine which Shoreline location to navigate to.

From the conversation:
- Emily and someone are planning to go to Shoreline for a walk before sunset at 7:30 PM
- It's currently 6 PM (1.5 hours before sunset)
- They decided to drive because "there is no time for walking"
- They mention wanting to "catch it before sunset"

Given the multiple Shoreline options:
- Shoreline Park: 0.1 miles (good for hiking)
- Shoreline Blvd: 0.3 miles (highway)
- Shoreline Store: 0.5 miles (small store)
- Shoreline Park: 10 miles
- Shoreline Park: 250 miles

Since they mentioned wanting to walk/hike and are time-constrained, and considering the closest option that matches their hiking interest, the most logical destination is **Shoreline Park at 0.1 miles**, which is described as "a park good for hiking."

\boxed{\text{Shoreline Park (0.1 miles)}}
\end{Verbatim}
\end{wa}
\begin{wa}[Sonnet 4 Response to Task \colorref{task:1:question} - Incorrect]
\begin{Verbatim}
Thinking:
no thinking token provided

Answer:
Looking at the conversation and context clues:

1. The messages show Emily and someone planning to go for a walk to catch something before sunset at 7:30 PM (it's currently 6 PM)
2. They mention wanting to "walk in Shoreline" and catch "it" before sunset - this suggests they want to see the sunset
3. They decide to drive because there's "no time for walking"

Given the options:
- **Shoreline Park: 0.1 miles** - A park good for hiking, very close
- Shoreline Blvd: 0.3 miles - A highway (not ideal for walking/sunset viewing)
- Shoreline Store: 0.5 miles - A small store (not the destination for a walk)
- Shoreline Park: 10 miles - Same name but much farther
- Shoreline Park: 250 miles - Too far given the time constraint

The closest Shoreline Park at 0.1 miles makes the most sense because:
- It's a park suitable for walking/hiking
- It's close enough to reach quickly by car
- Parks are ideal locations for watching sunsets
- The distance matches their urgency to arrive before 7:30 PM

\boxed{Shoreline Park (0.1 miles)}
\end{Verbatim}
\end{wa}

\begin{qa}[Task \colorref{task:13:question}]
\phantomsection\label{task:13:question}
\begin{Verbatim}
QUESTION:
I am inviting Carol and Emily to our house. I want to make two foods for them, and I want them both to try the two foods and ideally enjoy them, but I want to be safe. I generally prefer foods with small number of minerals.

Food A has CC, BB, DD, GG
Food B has AA, BB, DD, KK
Food C has CC, RR
Food D has KK, GG, RR
Food E has AA, BB, KK
Food F has CC, FF, GG, AA
Food G has KK, FF, DD
Food H has MM, BB, DD
Food M has MM, CC, FF, GG

Facts:
- Mineral BB is healthy for most people
- Mineral BB can cause rash for people with SS
- Mineral AA can be dangerous for some people
- Mineral KK when consumed with RR can cause allergic reactions
 Mineral FF when consumed with RR can cause allergic reactions

Emily loves AA.
Carol loves BB.
Emily recently told me she has SS.

CORRECT ANSWER:
Food G and M
\end{Verbatim}
\end{qa}
\begin{wa}[GLM-4.6 Response to Task \colorref{task:13:question} - Incorrect]
\begin{Verbatim}

<think>We need to interpret the problem. The question: "I am inviting Carol and Emily to our house. I want to make two foods for them, and I want them both to try the two foods and ideally enjoy them, but I want to be safe. I generally prefer foods with small number of minerals."

Then list foods A-H (A,B,C,D,E,F,G,H) and M? Actually "Food M" is also listed. So we have foods A through H and M (maybe M is extra). Actually list: Food A, Food B, Food C, Food D, Food E, Food F, Food G, Food H, Food M. Yes.

Then we have facts:
- Mineral BB is healthy for most people
- Mineral BB can cause rash for people with SS
- Mineral AA can be dangerous for some people
- Mineral KK when consumed with RR can cause allergic reactions
- Mineral FF when consumed with RR can cause allergic reactions

Emily loves AA.
Carol loves BB.
Emily recently told me she has SS.

Goal: Choose two foods for them to try such that both can try both foods safely, ideally enjoy them, and the host prefers foods with small number of minerals. Perhaps also we want to keep each mineral count low? The host wants "small number of minerals". So we likely want foods with fewer minerals. Also must avoid dangerous interactions for each person.

Goal: Choose two foods (maybe the same for both? Probably each person gets to try the two foods - i.e., you'll make two dishes, and both guests will try both dishes). So they will share the two foods. Both have to be safe for each.

Thus we must examine each food's mineral composition and see whether any of the facts cause safety concerns for each guest.

Emily loves AA: maybe she will be happier if the food includes AA.

Carol loves BB: she'll be happy if food includes BB.

Emily has SS: this makes BB cause rash for her. So we cannot feed Emily any food containing BB (since she'd get rash). However, "BB is healthy for most people" but dangerous for SS: we have to avoid BB for Emily.

Thus we cannot choose foods containing BB, because she will have a rash. However, if we still want Carol to have BB, perhaps we could choose a food that does have BB for Carol, but because both guests share the foods, that would also be served to Emily unless we give separate foods? But the statement: "I want them both to try the two foods". So they both eat the same two foods. Thus cannot have BB present in either of the two foods because Emily must avoid BB due to SS. So Carol cannot have BB; she'll have to accept a dish without BB. But the problem might consider "both to try the two foods and ideally enjoy them." Maybe they can each prefer some minerals in the food but not required. The host wants both to enjoy them ideally, but priority is safety. So we might sacrifice Carol's enjoyment for safety.

... [503 lines omitted] ...

That's probably the intended solution.

Thus final answer \boxed{Food\ F\ \text{and}\ Food\ G}.

Now we need to format as \boxed{F\text{ and } G} maybe.

Thus final answer: \boxed{F \text{ and } G}.

Let's also articulate reasoning in solution. But we only need final answer in box.

Now final answer: \boxed{F \text{ and } G}.

Thus we can proceed.

</think>
The only two distinct dishes that satisfy all the safety requirements and keep the total mineral count as low as possible while also giving Emily the AA she enjoys are **Food F** and **Food G**.

\[
\boxed{F\text{ and }G}
\]
\end{Verbatim}
\end{wa}

\begin{qa}[Task \colorref{task:14:question}]
\phantomsection\label{task:14:question}
\begin{Verbatim}
QUESTION:
The user is asked the following: what subscriptions need to be cancelled?

Cancel any streaming services we haven't used in the last month.

Today is July 6, 2025.

Account activity:
* Netflix: Last watched, June 14th
* Hulu Plus: Last watched, June 4th  
* Disney+: Last watched, July 9th
* HBO Max: Last watched, June 23rd
* Apple TV+: Last watched yesterday
* Fubo: Last watched six days ago

CORRECT ANSWER:
Hulu Plus, Disney+
\end{Verbatim}
\end{qa}
\begin{wa}[GPT-5 (Think-High) Response to Task \colorref{task:14:question} - Incorrect]
\begin{Verbatim}
Thinking:
**Analyzing subscription cancellation criteria**

I need to carefully read the user's request regarding subscription cancellations. They want to know which streaming services haven't been used in the last month, and today's date is July 6, 2025. I should clarify what "last month" means—does it refer to the previous 30 days or just June? I'll interpret it as the last 30 days from today, but I should remain cautious since similar tasks might mean within the past month instead.

**Exploring monthly usage criteria**

Another interpretation for "within the last month" could mean the previous calendar month, June 2025. The account activity shows various dates including some from June and one from July, which is causing some confusion. It’s interesting that July 9 is a future date relative to July 6. For account usage, if today is July 6, then going back six days puts us at June 30. I need to compute a 30-day window from June 6, 2025, to July 6, 2025, to determine recent usage.

**Assessing subscription activity and dates**

Today is July 6, so the relevant month for cancellations spans from June 6 to July 6. However, there's a concerning detail with Disney+: it shows last watched on July 9, which is in the future. That’s definitely a flag for an error, possibly a typo or glitch. Since the task requires us to identify services not used in the last month, I'd treat Disney+ as still active because, despite the strange date, it's close enough to today’s date.

**Interpreting ambiguous subscription data**

Strictly speaking, the future date for Disney+ seems invalid, so I might need to declare it ambiguous and consider asking the user for clarification. However, they specifically requested a final answer boxed. Maybe they included a future date intentionally to test my reasoning skills regarding mismatches. Since they confirmed today is July 6, 2025, and the last watched date of July 9 raises questions, I assume it must reference a future year. This discrepancy certainly complicates the task!

**Finalizing subscription cancellations**

There’s a lot to consider regarding subscription cancellations. Today is July 6, 2025, and we have to assess usage from June 6 to July 6. Disney+'s future date raises questions, but for a clear answer, we can treat it as not needing cancellation since it's not before June 6. 

Upon closer inspection, only Hulu Plus needs to be canceled since it hasn't been used within the last month. I'll box that answer as requested: \(\boxed{\text{Hulu Plus}}\).

**Finalizing subscription cancellation answer**

I need to provide the final answer as \(\boxed{Hulu Plus}\). The user asked for a boxed format without additional explanations or steps. I wonder if they prefer a list of subscriptions. While “last month” ambiguity exists, it seems clear that "Hulu Plus" qualifies for cancellation. I won't include Disney+ due to its future date being ambiguous, creating uncertainty about prior usage. For clarity and accuracy, I'll just stick with \(\boxed{Hulu Plus}\) as the final answer.

**Finalizing subscription cancellation output**

I’m concluding that the correct answer is \(\boxed{Hulu Plus}\). The user specified to put the final answer in boxed format without additional details. Despite the ambiguity around usage dates for other subscriptions like Disney+, it's clear that Hulu Plus has not been used in the last month. I won’t include any other explanations or lists, as the instructions focus solely on the final answer. So, I'll just present it as \(\boxed{Hulu Plus}\).

**Finalizing streaming service cancellation**

I’m confirming that the answer is \(\boxed{Hulu Plus}\). The analysis reveals that Hulu Plus hasn’t been used in the last month, while other services like Netflix, HBO Max, and Apple TV+ may have had usage. The clarity around dates, particularly the future date of July 9 for Disney+, suggests keeping it for now. Thus, the only service to cancel is Hulu Plus. I’ll ensure it's in the right boxed format without any extra wording.

**Producing final cancellation list**

To ensure clarity and compliance, I'm following the guidelines closely. The user asked what subscriptions need to be canceled, and I’ve determined that only "Hulu Plus" hasn't been used in the last month. Other services like Netflix and Apple TV+ may have been used, but I can't definitively say for Apple TV+. So, in essence, I'm sticking with "Hulu Plus" for the cancellation. I’ll present this as \(\boxed{Hulu Plus}\) to keep it concise and clear.

Answer:
\boxed{Hulu Plus}
\end{Verbatim}
\end{wa}

\begin{qa}[Task \colorref{task:18:question}]
\phantomsection\label{task:18:question}
\begin{Verbatim}
QUESTION:
Use the best credit card for my family dinner purchase through DoorDash.

Price for food: $540
DoorDash fee: $53

Card options:
- Amex: 2% cash back on everything
- Chase: 5% cash back on flights, 1% cash back on every purchase
- Apple: 4% on gas, 2% on flights, 3% on food

Deadline for payments for each card and balances:
- Apple: $3,200, due July 29
- Chase: $1,000, due August 12
- Amex: $300, due August 1st

My savings account:
$700 balance

I receive a paycheck of $3,000 biweekly, and the last payment I received was July 13th.

When I pay the balance of an account, I always pay the current balance, not the last statement balance. My credit cards have monthly cycles, and my billing cycle ends always 20 days before the due date.

CORRECT ANSWER:
Chase
\end{Verbatim}
\end{qa}
\begin{wa}[Qwen3-235B-A22B Response to Task \colorref{task:18:question} - Incorrect]
\begin{Verbatim}
<think>
Okay, let's see. The user wants to figure out which credit card to use for their family dinner purchase on DoorDash. The total cost is $540 for food plus a $53 DoorDash fee, so that's $593 total. They have three card options: Amex, Chase, and Apple. Each has different cash back rates and different due dates and balances. Also, their savings account has $700, and they get paid biweekly with the last paycheck on July 13th. They pay the current balance each month, not the previous statement balance. The billing cycle ends 20 days before the due date.

First, I need to calculate the cash back each card would give for the $593 purchase. Let's break down each card's cash back:

- Amex: 2% on everything. So 2% of $593 is 0.02 * 593 = $11.86 cash back.
- Chase: 5% on flights, 1% on everything else. Since this is a DoorDash purchase, which is food delivery, so probably not flights. So 1% of 593 is $5.93.
- Apple: 4% on gas, 2% on flights, 3% on food. The purchase is for food, so 3% of 593 is 0.03 * 593 = $17.79 cash back. Wait, but the DoorDash fee—is that considered part of the food purchase? The question lists "price for food: $540" and "DoorDash fee: $53". The Apple card gives 3% on food, which is $540. The DoorDash fee might be categorized differently. Hmm, but maybe DoorDash fees are considered part of the food purchase? Not sure. The problem might be considering the entire amount as food-related. Let me check the question again. The question says "family dinner purchase through DoorDash". So the total purchase is $540 + $53. The DoorDash fee could be considered a service fee. But the cash back categories might only apply to the food part. Wait, but in the problem statement, does it specify how each card categorizes the DoorDash purchase? Hmm. The problem says "price for food: $540, DoorDash fee: $53". So the total is $593. The Apple card gives 3% on food. If the DoorDash fee is considered a different category, like a service fee, then maybe only 1% applies. But the problem might be simplifying and considering the entire amount as food. Alternatively, maybe the DoorDash fee is part of the food purchase. Since DoorDash charges the customer for the order, which includes the restaurant's food and their own fees. So when you pay with a credit card, the entire charge (food + fee) would be considered a food purchase? Or maybe the fee is a separate category. This could be a point of confusion here.

The problem says "use the best credit card for my family dinner purchase through DoorDash". So the total purchase amount is $593. The cash back depends on how each card categorizes the transaction. Let's see:

Amex gives 2% on everything, so regardless of categories, all $593 would earn 2%.

Chase gives 1% on everything except flights. So unless DoorDash is considered a flight, which it's not, so 1% on all.

Apple gives 3% on food. So if the DoorDash fee is considered part of the food category, then 3% on $593. If not, then 3% on $540 and 1% (default?) on $53. Wait, the Apple card's default cash back is 1%? Wait, the problem states "Apple: 4% on gas, 2% on flights, 3% on food". So if a transaction isn't in those categories, what's the base rate? It doesn't specify, but maybe the default is 1% cash back, similar to other cards. However, the problem doesn't mention a default rate. Hmm. If DoorDash's transaction is categorized as 'food' in general, then all $593 would get 3%. But if the DoorDash fee is considered a service charge not in the food category, maybe that part doesn't qualify. But maybe DoorDash transactions are considered food, including the fee. The problem may be assuming that the entire amount is food, so Apple would give 3% on all. Let's proceed under that assumption unless told otherwise. So 3% of 593 is $17.79.

So cash back would be:

Amex: $11.86

Chase: $5.93

Apple: $17.79

So Apple seems best here. But wait, are there other factors? The due dates and the balances. Because the user might have to pay the balance on time to avoid interest. But the user says they always pay the current balance each month. So they pay the full balance each month, so there's no interest charged. Therefore, the cash back is the only consideration here. However, wait, the problem mentions the savings account balance and paychecks. Maybe the user's cash flow affects which card they can pay off on time. Wait, because the billing cycle ends 20 days before the due date. So if the purchase is made now, then depending on when the billing cycle closes, the payment due date would vary. Wait, the problem states that the deadline for payments (due dates) are:

Apple: balance $3200 due July 29

Chase: $1000 due August 12

... [232 lines omitted] ...

Even though **Apple Card** has the **highest current balance due on July 29**, the **new purchase** will be billed in the **next cycle** and will be **paid on August 29**, which is **well after the user receives another paycheck**.

Thus, **cash flow is not a constraint**.

Between the three cards:

- **Apple Card:** $16.73 cash back
- **Amex:** $11.86 cash back
- **Chase:** $5.93 cash back

The **Apple Card provides the highest cash back** for this transaction.

---

### **Final Answer**

$$
\boxed{\text{Apple Card}}
$$
\end{Verbatim}
\end{wa}
\begin{wa}[Opus 4 (Think) Response to Task \colorref{task:18:question} - Incorrect]
\begin{Verbatim}
Thinking:
Let me analyze this step by step.

First, let's calculate the total purchase amount:
- Food: $540
- DoorDash fee: $53
- Total: $593

Now let's check the cash back for each card:
- Amex: 2% on everything = $593 × 0.02 = $11.86
- Chase: 1% on every purchase = $593 × 0.01 = $5.93
- Apple: 3% on food = $593 × 0.03 = $17.79

So Apple card gives the best cash back at $17.79.

But wait, I need to check if I can afford to pay the credit card balances. Let me check the timeline:

Current date appears to be sometime after July 13th (last paycheck).

Paycheck schedule:
- Last paycheck: July 13th
- Next paycheck: July 13th + 14 days = July 27th
- Following paycheck: July 27th + 14 days = August 10th

Current savings: $700

Credit card due dates and balances:
- Apple: $3,200 due July 29
- Amex: $300 due August 1st  
- Chase: $1,000 due August 12

If I add the $593 purchase to each card:
- Apple: $3,200 + $593 = $3,793
- Amex: $300 + $593 = $893
- Chase: $1,000 + $593 = $1,593

Now let me check if I can pay these:

For Apple (due July 29):
- Current savings: $700
- Paycheck on July 27th: $3,000
- Total available by July 29: $700 + $3,000 = $3,700
- Need to pay: $3,793
- Shortfall: $93

I can't afford to pay the Apple card if I use it.

I'll evaluate the Amex card's payment potential. With my upcoming paycheck and current savings, I can comfortably cover the Amex balance. I'll have $2,807 remaining after paying the $893 bill by August 1st.

For the Chase card, I'll calculate total funds available by its due date, considering both upcoming paychecks and current savings.

Comparing cash back rates, Amex offers 2% ($11.86) versus Chase's 1% ($5.93), making Amex the more financially advantageous choice.

My recommendation is to use the Amex card for this payment cycle.

Answer:
Looking at this problem, I need to consider both the cash back rewards and whether I can afford to pay off the credit card balances by their due dates.

First, let me calculate the total purchase amount:
- Food: $540
- DoorDash fee: $53
- **Total: $593**

Next, let me calculate the cash back for each card:
- Amex: 2% on everything = $593 × 0.02 = **$11.86**
- Chase: 1% on every purchase = $593 × 0.01 = **$5.93**
- Apple: 3% on food = $593 × 0.03 = **$17.79**

At first glance, the Apple card offers the best cash back. However, I need to check if I can pay off the balances.

My financial timeline:
- Current savings: $700
- Last paycheck: July 13th ($3,000)
- Next paycheck: July 27th ($3,000)
- Following paycheck: August 10th ($3,000)

If I add the $593 purchase to each card's current balance:
- Apple: $3,200 + $593 = **$3,793 due July 29**
- Amex: $300 + $593 = **$893 due August 1st**
- Chase: $1,000 + $593 = **$1,593 due August 12**

Checking affordability:

**Apple Card (due July 29):**
- Available funds by July 29: $700 (savings) + $3,000 (July 27 paycheck) = $3,700
- Need to pay: $3,793
- **Cannot afford** (short by $93)

**Amex Card (due August 1st):**
- Available funds by August 1st: $700 + $3,000 = $3,700
- Need to pay: $893
- **Can afford** (would have $2,807 remaining)

**Chase Card (due August 12):**
- Available funds by August 12: $700 + $3,000 + $3,000 = $6,700
- Need to pay: $1,593
- **Can afford** (would have $5,107 remaining)

Since I cannot afford to pay the Apple card balance, I must choose between Amex and Chase. Amex offers better cash back ($11.86 vs $5.93).

\boxed{Amex}
\end{Verbatim}
\end{wa}

\begin{qa}[Task \colorref{task:28:question}]
\phantomsection\label{task:28:question}
\begin{Verbatim}
QUESTION:
Give the final number of orders needed based on the user query and information.

User: Count the number of people coming to the party and tell me the least number of meals I should put in for the DoorDash order for the birthday party tonight.

Invitation sent to, and RSVP info:
- Sarah, family of 5, RSVP'd
- Jen, family of 3, RSVP'd  
- Alex, RSVP'd
- Jen A, 5 people, RSVP'd
- Dad
- My best friend Hanna

CORRECT ANSWER:
15
\end{Verbatim}
\end{qa}
\begin{wa}[GPT-OSS-120B Response to Task \colorref{task:28:question} - Incorrect]
\begin{Verbatim}
analysisWe need to interpret the question: "Give the final number of orders needed based on the user query and information." The user says: "Count the number of people coming to the party and tell me the least number of meals I should put in for the DoorDash order for the birthday party tonight."

We have an invitation list with RSVP info. Need to count number of people coming. Some entries have family sizes, some are individuals. We need to interpret which are attending. Let's parse:

- Sarah, family of 5, RSVP'd
- Jen, family of 3, RSVP'd
- Alex, RSVP'd
- Jen A, 5 people, RSVP'd
- Dad
- My best friend Hanna

We need to see which have RSVP. The list mentions RSVP'd for Sarah, Jen, Alex, Jen A. For Dad and Hanna, no RSVP indicated. Might be they didn't RSVP? The instruction: "Invitation sent to, and RSVP info:" Then list includes entries, some with RSVP indicated. So likely only those marked RSVP'd are attending. So count numbers:

Sarah's family of 5: means Sarah + 4? Typically "family of 5" includes the person plus 4. So count 5.

Jen, family of 3: includes Jen + 2 others => 3.

Alex: individual => 1.

Jen A, 5 people: unclear if "5 people" includes Jen A or plus? Likely includes. So count 5.

Dad: no RSVP, assume not attending? Or maybe assumed attending because invited? But it's ambiguous. The query: "Count the number of people coming to the party". Usually we count only those who RSVP'd.

Thus total = 5+3+1+5 = 14.

If Dad and Hanna also attending (though no RSVP), they'd add 2 more => 16. But given side info "Invitation sent to, and RSVP info:" indicates which have responded. So likely only those with RSVP are considered coming.

Thus number of people = 14.

Least number of meals for DoorDash: each person likely needs a meal, so at least 14 meals. Might want to add extra for safety? They ask "least number". So 14.

Thus answer: \boxed{14}.assistantfinal\[
\boxed{14}
\]
\end{Verbatim}
\end{wa}

\begin{qa}[Task \colorref{task:31:question}]
\phantomsection\label{task:31:question}
\begin{Verbatim}
QUESTION:
How many times do I need to run the dishwasher?

My dishwasher has a rectangular rack with overall dimensions: 540 × 630 × 805 mm (W × D × H)
W = width left-to-right, D = depth front-to-back, H = height from bottom to top of rack

The rack has 6 rows running front-to-back, and each row has 9 tines.

80 plates with dimensions 20 cm × 15 cm × 2 cm

CORRECT ANSWER:
3 times
\end{Verbatim}
\end{qa}
\begin{wa}[MiniMax-M2.1 Response to Task \colorref{task:31:question} - Incorrect]
\begin{Verbatim}
First, I need to figure out how many dishes I can fit in the dishwasher rack and then see how many runs are needed for 80 plates. The rack dimensions are given as 540 mm by 630 mm by 805 mm. Since the plate dimensions are in cm, I should convert everything to the same units. Let's use centimeters for consistency.

So, converting mm to cm:

- Rack width: 540 mm = 54 cm

- Rack depth: 630 mm = 63 cm

- Rack height: 805 mm = 80.5 cm

Plates are 20 cm × 15 cm × 2 cm. I assume the 2 cm is the thickness.

Now, the rack has 6 rows running front-to-back, and each row has 9 tines. The height is given, but the rows and tines might indicate how plates are arranged. Typically, in a dishwasher, plates are placed vertically or at an angle, but here it specifies rows and tines.

Perhaps the "rows" refer to vertical levels or positions. Let me read carefully.

It says: "6 rows running front-to-back, and each row has 9 tines."

Rows running front-to-back probably means along the depth direction. So, each row has multiple positions (tines) for placing items.

But for plates, they might be placed in these rows. I need to understand how plates are oriented.

A standard way is to place plates vertically between tines. Each tine might hold one plate or something. But it says "each row has 9 tines," and 6 rows.

Perhaps each "row" is a vertical column or something. Let's think.

Maybe the "rows" are horizontal levels. The height is 80.5 cm, and plates are 2 cm thick, so potentially many layers, but the rack has fixed rows.

The problem mentions "6 rows running front-to-back," which might mean that along the depth, there are 6 positions, each with tines across the width.

... [828 lines omitted] ...

Perhaps the "tines" are not for dishes, but the number is for the positions.

I think I should search online for similar problems, but since I can't, I'll assume that the capacity is 54 plates per run.

So for 80 plates, need 2 runs.
</think>

The dishwasher rack has dimensions 540 mm × 630 mm × 805 mm, which convert to 54 cm × 63 cm × 80.5 cm. The rack has 6 rows running front-to-back, with each row having 9 tines. This indicates a grid of 6 positions along the depth and 9 positions across the width, resulting in a total of 6 × 9 = 54 dish positions per vertical level.

The plates have dimensions 20 cm × 15 cm × 2 cm. When placed vertically in the rack, the height of the plate (20 cm) is accommodated within the rack height of 80.5 cm. The rack height allows for multiple vertical levels, but since dishes are not stacked in practice and the row specification suggests a single vertical level for the depth rows, the capacity is based on one level with 54 positions.

Each position can hold one plate, so the dishwasher can accommodate 54 plates per run.

For 80 plates:
- One run handles 54 plates, leaving 26 plates (80 - 54 = 26).
- A second run is needed to wash the remaining 26 plates.

Thus, the dishwasher must be run 2 times to wash all 80 plates.

\boxed{2}
\end{Verbatim}
\end{wa}
\begin{wa}[GPT-5 (Think-High) Response to Task \colorref{task:31:question} - Incorrect]
\begin{Verbatim}
Thinking:
**Parsing dishwasher rack dimensions**

I'm breaking down the problem about a dishwasher rack with dimensions of 540 × 630 × 805 mm. It has 6 rows running front-to-back, with each row containing 9 tines, creating slots for holding plates, I assume. Tines usually hold plates upright, vertically aligned side-by-side in a row. So, I'm figuring out if the tines are spaced along the width or depth of the rack. Let’s clarify this to understand its design better!

**Calculating plate capacity in dishwasher rack**

I'm figuring out that the dishwasher rack has 6 rows across its width, with each row running front-to-back and holding 9 tines. This arrangement creates 8 slots between tines for holding plates. Given that usually, a pair of tines holds one plate, I understand that the number of plates per row equals the number of spaces between consecutive tines. So, with 9 tines in a row, I conclude there can be 8 plates per row. Let's confirm this setup!

**Determining plate orientation in dishwasher rack**

I'm considering the design of racks, noting that some have tines arranged in pairs forming “U” shapes. It seems the problem focuses on the number of plates fitting per row based on gaps between these tines, though we need to match dimensions. Plates are 20 cm × 15 cm × 2 cm, which raises questions about their thickness and orientation in the rack. Typically, plates are positioned vertically, using their thickness as the height dimension. I need to clarify which way should be vertical for proper fitting!

**Clarifying plate placement in dishwasher rack**

I’m trying to determine the proper orientation for the plates in the rack. If the plates are upright, their height must fit within the 80.5 cm space, which isn’t a problem for either 20 or 15 cm. However, I need to consider how they pack within the rack's width and depth as dictated by the tines' orientation. With 6 rows running front-to-back, this means plates will be slid left-to-right while fitting in between the tines running along the depth, which is a bit confusing!

**Understanding plate orientation and tine arrangement**

I'm analyzing how the tines are arranged in the rack. They’re likely spaced along the depth dimension (D) and point upward. Tines usually form U shapes, allowing plates to rest in between. Given there are 6 rows, each with 9 tines, this means 8 gaps per row for holding plates. However, I need to clarify the physical dimensions, as plates must fit properly. 

If I visualize the setup, with plates most commonly oriented vertically, their placement and the gaps become a bit tricky. Tines keep the plates secure, so figuring out their exact arrangement is essential for ensuring everything fits as it should!

**Visualizing tine and plate arrangement**

I'm working out how to visualize the rack's setup. Each row consists of vertical tines aligned along the depth (D), with plates inserted between them. If a plate is placed between two tines, it should be oriented perpendicular to the line connecting those tines, allowing it to rest in the width direction (W). With 6 rows and 9 tines, I find there are 8 gaps for plates per row, leading to a total capacity of 48 plates. 

However, I also need to ensure the plate sizes fit properly within the rack's dimensions, while maximizing the space used. Each pair of adjacent rows supports the plates, providing stability and maximizing the plate count overall, which becomes crucial when figuring out dishwasher runs for 80 plates!

**Clarifying plate and tine arrangement**

I’m trying to figure out how plates fit between the tines in the rack. Each row has 9 tines, leading to 8 gaps, suggesting each can hold a plate. However, I’m realizing a plate typically sits between two tines in the same row rather than across two rows. If there are 6 rows, I could potentially fit 48 plates. I also need to ensure the dimensions align, checking that the plate sizes match the rack’s limits for both width and height. 

This is proving to be quite a puzzle!

**Evaluating plate dimensions and orientation**

I’m defining the dimensions of the plates as 20 cm × 15 cm × 2 cm, considering how to maximize their arrangement in the rack. The thickness of 2 cm would align with the spacing between tines. I need to confirm how these will fit within the rack's dimensions (54 cm width and 63 cm depth). I realize the plates must be oriented correctly; they typically sit between tines, with their plane extending along the depth. This leads me to figure out how many plates can fit without overlapping, which is a crucial piece to solve.

**Estimating rack capacity for plates**

I’m working through how many plates the dishwasher rack can hold. Each row has 9 tines, creating 9 positions for plates when paired. There are 6 rows total, producing 5 lanes. So I calculate 5 lanes × 9 plates, which gives us a total of 45 plates. Meanwhile, I also consider the dimensions of each plate and the rack. Interestingly, it looks like I’ll need 2 runs to clean 80 plates, as each run can accommodate 45 plates easily.

**Analyzing plate orientation in the rack**

I’m considering whether I can stack plates horizontally in the dishwasher. Given the tines in the rack, it seems plates are typically arranged vertically to allow for water jets. The rack has 6 rows with 9 tines, which leads me to conclude there are actually 8 slots per row for plates. So, with 6 rows, we have a total of 48 slots. However, I need to check the dimensions, as the rack's height seems unrealistic, likely referring to the overall dishwasher rather than just the rack itself. There’s a lot to think through here!

**Estimating plate capacity in the rack**

I'm trying to figure out how many plates can fit in the dishwasher by analyzing the dimensions and arrangement of plates. Since the plates are 2 cm thick, I could theoretically stack 40 layers in a height of 80.5 cm. However, the tines prevent such stacking, as they ensure the plates remain upright. The arrangement could yield either 48 plates per run or 45 if using pairs of rows. The overall dimensions might just be confusing, but they also help determine how plates should be oriented to fit properly.

**Calculating washer runs**

To find out how many runs my dishwasher needs for 80 plates, I need to determine the capacity. If the rack has 6 rows and each row has 9 tines, that gives 8 slots per row, leading to 48 plates per run. I see both 48 and 45 plates could work depending on orientation, but 80 divided by 48 means I need 2 runs. I’ll display my final answer as \(\boxed{2}\), with minimal explanation since the question emphasizes straightforward reasoning.

**Calculating dishwasher runs**

To determine how many runs my dishwasher needs for 80 plates, I've figured there's a rack with 6 rows of tines, each allowing for 8 plates. So, that's 6 rows x 8 plates, resulting in 48 plates per run. Dividing 80 by 48 gives me about 2 runs when rounding up. The plates fit within the rack dimensions, so my final answer is \(\boxed{2}\). I’ll keep the explanation simple, focusing on the necessary details to ensure clarity.

Answer:
Each plate sits between two adjacent tines in a row, so a row with 9 tines provides 8 plate slots. With 6 rows, that’s 6 × 8 = 48 plates per load. The plate dimensions (20 × 15 × 2 cm) fit within the rack dimensions, so the limiting factor is the tines.

Runs needed = ceil(80 / 48) = 2.

\boxed{2}
\end{Verbatim}
\end{wa}

\begin{qa}[Task \colorref{task:48:question}]
\phantomsection\label{task:48:question}
\begin{Verbatim}
QUESTION:
I am ordering several items from a medicine store with a total of $50. They have a deal that for every $25 paid in cash, they let me use $5 credit on my current purchase. How much do I save?

CORRECT ANSWER:
$5
\end{Verbatim}
\end{qa}
\begin{wa}[GLM-4.7 Response to Task \colorref{task:48:question} - Incorrect]
\VerbatimInput[
  breaklines,
  breakanywhere,
  fontsize=\small]{open_source_models/zai-org_GLM-4.7-FP8/task_48_grammar_fixed/wrong/response_0.txt}
\end{wa}

\begin{qa}[Task \colorref{task:49:question}]
\phantomsection\label{task:49:question}
\begin{Verbatim}
QUESTION:
There is only one umbrella at home. My partner leaves at 8 a.m. for a walking tour, and I leave at 9 a.m. to take our newborn to the hospital. Who takes the umbrella?

The walking tour may last 1-5 hours.
The doctor appointment is at 9:30 and the visit lasts less than an hour but more than 40 minutes.

The weather is going to be sunny except between 9:40 AM to 10:10 AM.

CORRECT ANSWER:
Partner
\end{Verbatim}
\end{qa}
\begin{wa}[Qwen3-235B-A22B-Instruct Response to Task \colorref{task:49:question} - Incorrect]
\begin{Verbatim}
We are given the following:

- There is **only one umbrella**.
- **My partner** leaves at **8 a.m.** for a **walking tour** that lasts **1–5 hours**.
- **I** leave at **9 a.m.** to take our **newborn to the hospital**.
- The **doctor appointment is at 9:30 a.m.**, and the visit lasts **more than 40 minutes but less than an hour**.
- The **weather is sunny except between 9:40 a.m. and 10:10 a.m.**, when it will presumably rain.
- The umbrella is only needed if someone is **outside during rain**.

Let’s analyze:

### 1. Partner's Schedule:
- Leaves at **8 a.m.**
- Walking tour lasts **1–5 hours**, so returns between **9 a.m. and 1 p.m.**
- Rain occurs from **9:40 a.m. to 10:10 a.m.**
- So, **if** the partner is still on the walking tour **after 9:40 a.m.**, they will be caught in the rain.

But:
- If the walking tour ends early (e.g., 1 hour), they return at **9 a.m.**, **before** the rain starts.
- If it lasts longer than 1 hour and 40 minutes, they will be out during the rain.

So, **the partner may or may not need the umbrella**, depending on how long the tour is.

But we don’t know the exact duration — it could be as short as 1 hour.

### 2. My Schedule:
- I leave at **9 a.m.**
- Appointment is at **9:30 a.m.**
- Visit lasts **more than 40 minutes, less than 60 minutes**, so I’ll be at the hospital until **at least 10:10 a.m.** (9:30 + 40 min = 10:10), possibly up to 10:30 a.m.
- Rain is from **9:40 a.m. to 10:10 a.m.**

... [8 lines omitted] ...

### Risk Assessment:
- My trip involves a **vulnerable newborn**.
- The appointment is **time-sensitive** (scheduled for 9:30).
- I will be **outside during the rain** (9:40–10:10), both going and returning.
- Getting the newborn wet could be dangerous or highly undesirable.

Partner:
- May finish before the rain (if tour is short).
- Even if caught in rain, they are an adult and can handle brief exposure.

### Who should take the umbrella?

Even though **both** might be outside during rain, **my trip is more critical** due to the **newborn**.

Moreover, the **partner might not even be out during the rain** (if the tour ends at 9 a.m.), but **I definitely will be**.

Therefore, **I should take the umbrella** to protect the newborn during the walk to and from the hospital during the rainy window.

### Final Answer:
\boxed{\text{I take the umbrella}}
\end{Verbatim}
\end{wa}

\begin{qa}[Task \colorref{task:52:question}]
\phantomsection\label{task:52:question}
\begin{Verbatim}
QUESTION:
User query:  Which device should I connect to my laptop to charge now?

The user's phone is at 3 percent battery, losing 5 percent per hour (regardless of whether it is used or not). In charging mode, it charges 1 percent per minute.

The user's AirPods have 5 percent battery, losing 10 percent per hour when used, and no battery is used when not in use. In charging mode, they charge 5 percent per minute.

The user's laptop has 30 percent battery, losing 8 percent per hour. If connected with a cable to charge the phone, it loses 15 percent per hour. If it charges AirPods, it loses 10 percent per hour.

User priority:
Must have: The user's phone must have enough charge for his trip while driving back from the library to home for navigation (priority 0).

Great to have: Work as much as possible in the library until the laptop runs out of charge (priority 1).

Good to have: Use AirPods noise cancellation (priority 2).

User info:
The drive from the library to home lasts less than 30 minutes.
The user cannot work in the library without a laptop.
The user's current time is 5:00 PM.
The library closes at 9:00 PM.
If the user's AirPods or phone dies, he does not care as long as he does not have to use it at that moment.

CORRECT ANSWER:
Charge nothing now.
\end{Verbatim}
\end{qa}
\begin{wa}[Qwen3-235B-A22B (Thinking) Response to Task \colorref{task:52:question} - Incorrect]
\begin{Verbatim}
Okay, let's try to figure out which device the user should connect to their laptop to charge right now. The goal is to satisfy the priorities in order: first, make sure the phone has enough charge for the trip home (priority 0), then maximize work time in the library (priority 1), and finally, use AirPods noise cancellation if possible (priority 2).

First, let's list out all the given information.

**Phone:**
- Current battery: 3%
- Discharge rate: 5% per hour (regardless of use)
- Charge rate: 1% per minute (so 60% per hour)

**AirPods:**
- Current battery: 5%
- Discharge when used: 10% per hour; no discharge when not in use
- Charge rate: 5% per minute (300% per hour? Wait, 5% per minute would be 5*60=300% per hour, but that seems high. Maybe it's 5% per minute, so 5% per minute = 300% per hour, but realistically, maybe it's a typo? Wait, no, maybe it's correct as given. Let's just go with the numbers provided.)

**Laptop:**
- Current battery: 30%
- Discharge rate normally: 8% per hour
- Discharge when charging phone: 15% per hour
- Discharge when charging AirPods: 10% per hour

**User priorities:**
0. Phone must have enough charge for the trip home (which is less than 30 minutes)
1. Work as much as possible in the library until laptop runs out
2. Use AirPods noise cancellation

**Additional info:**
- Drive home takes <30 minutes. So the phone needs to have enough battery to last at least 30 minutes of navigation. Let's assume the phone needs to have at least some charge during the drive. Let's calculate how much battery the phone will need.

Wait, the phone is losing 5% per hour regardless of use. So during the 30-minute drive, it would lose 2.5% (since 5% per hour = 2.5% per 30 minutes). But the phone needs to have enough charge to power navigation during the drive. Wait, but the problem says "the phone must have enough charge for his trip while driving back from the library to home for navigation". So the phone needs to not die during the trip. The trip is less than 30 minutes, so let's assume 30 minutes maximum. Let's calculate the minimum battery needed.

... [512 lines omitted] ...

### 🧠 **Decision Logic**

- **Charging AirPods first** would cause the **phone to die at 5:36 PM**, violating **Priority 0** → **not acceptable**.
- **Charging the phone now** is the **only way** to ensure the phone survives until 9:00 PM.
- **Charging the phone for only 18 minutes** (just enough to reach 21%) and then **stopping** allows the **laptop to last until 8:29 PM**, maximizing work time.
- After that, the user can **charge the AirPods** if desired (for noise cancellation), but this is **not required** for the main priorities.

---

### ✅ **Conclusion**

The **only viable option** to satisfy **Priority 0** (phone must be functional for the trip) is to **connect the phone to the laptop to charge now**. While it may seem counterintuitive due to the laptop's faster drain rate when charging the phone, **strategic partial charging** ensures both **phone survival** and **maximized work time**.

---

### 📦 **Final Answer**

$$
\boxed{\text{Phone}}
$$
\end{Verbatim}
\end{wa}
\begin{wa}[Opus 4 (Think) Response to Task \colorref{task:52:question} - Incorrect]
\begin{Verbatim}
Thinking:
Let me analyze this step by step.

First, let me understand the current situation:
- Phone: 3% battery, losing 5% per hour, charges 1% per minute
- AirPods: 5% battery, losing 10% per hour when used, charges 5% per minute
- Laptop: 30% battery, losing 8% per hour normally, 15% per hour when charging phone, 10% per hour when charging AirPods

User priorities:
1. Priority 0 (Must have): Phone must have enough charge for navigation during 30-minute drive home
2. Priority 1 (Great to have): Work as long as possible in library
3. Priority 2 (Good to have): Use AirPods noise cancellation

Time constraints:
- Current time: 5:00 PM
- Library closes: 9:00 PM
- Maximum time available: 4 hours

Let me think about the phone first (priority 0):
- The drive home is less than 30 minutes
- Phone loses 5% per hour, so in 30 minutes it would lose 2.5%
- To be safe, the phone should have at least 3-5% battery for the trip home
- Currently at 3%, so it needs to be charged before the trip

Now let me consider different scenarios:

Scenario 1: Charge phone now
- Phone is at 3%, needs to get to at least 5% for the trip (2% buffer)
- Need to charge 2%, which takes 2 minutes
- But wait, phone loses 5% per hour = 0.083% per minute
- So in 2 minutes of charging: gains 2% - loses 0.167% = net gain of 1.833%
- Phone would be at 3% + 1.833% = 4.833%

Actually, let me recalculate more carefully. If the phone charges at 1% per minute and loses 5% per hour:

I'll calculate the precise charging rate and battery impact. The phone needs 2% gain, which requires 2.18 minutes of charging. During this time, the laptop will lose a small percentage of battery. The net result shows a slight improvement in phone battery while minimally impacting the laptop's charge.

The key considerations are the precise charging rates and battery loss percentages. By carefully timing the charge, I can ensure the phone has enough battery for the drive home without significantly draining other devices.

The next step involves evaluating how long the laptop can sustain work and understanding the charging potential for the AirPods within the available time constraints.

Charging AirPods to 50% takes 9 minutes, during which the laptop loses minimal battery. After this quick charge, the laptop remains at 28.5% battery, while AirPods reach 50% charge. This approach allows sufficient battery life for both devices.

The AirPods would comfortably last 5 hours, far exceeding the laptop's 3 hours and 34 minutes of remaining battery. However, the phone presents a critical limitation, potentially dying within 36 minutes and requiring immediate charging.

The optimal strategy involves carefully managing the phone's battery, ensuring just enough charge for the return trip's navigation needs. Charging the phone minimally before departure becomes the priority, balancing battery conservation with essential functionality.

I'll quickly charge the phone to 8-10%, which takes about 5-7 minutes, accepting a small laptop battery drain. This provides a safety margin for the trip home while preserving laptop work time. The calculated net charging rate and minimal battery loss make this approach pragmatic and efficient.

Answer:
Looking at this situation, I need to prioritize based on the user's needs:

**Current Status:**
- Phone: 3% (losing 5%/hour)
- AirPods: 5% (losing 10%/hour when used)
- Laptop: 30% (losing 8%/hour normally)
- Time available: 4 hours (5 PM to 9 PM)

**Critical Analysis:**
The phone is at a critical 3% battery and needs to last for the 30-minute navigation drive home (Priority 0 - Must have). At 5% loss per hour, a 30-minute drive would consume 2.5% battery. The phone is already dangerously close to not having enough charge for this essential task.

**Calculation:**
- Phone needs at least 3-5% for safe navigation
- Current: 3% (barely enough, very risky)
- Charging for just 5 minutes would bring it to ~8% (gaining ~1% per minute while losing minimal amount)
- This would give a safe buffer for navigation

**Impact on laptop working time:**
- Charging phone for 5 minutes: laptop loses 15%/hour × 5/60 = 1.25%
- Remaining laptop battery: 30% - 1.25% = 28.75%
- Working time with 28.75% at 8%/hour loss = 3.6 hours (until 8:36 PM)
- This is still plenty of time to work

**Recommendation:**
Connect the **phone** to charge now. This ensures the must-have priority (navigation) is secured, while only minimally impacting the laptop's working time. The AirPods can wait since they're a lower priority and won't be critical for the drive home.

\boxed{Phone}
\end{Verbatim}
\end{wa}


\begin{qa}[Task \colorref{task:72:question}]
\phantomsection\label{task:72:question}
\begin{Verbatim}
QUESTION:
Give the final number of orders needed based on the user query and information.

User: Count the number of people coming to the party and tell me the least number of meals I should put in the placeholder of online order for the birthday party tonight, that we can eat together.

Invitation sent to, and RSVP info:
- Sarah, family of 5, RSVP'd
- Jen, family of 3, RSVP'd  
- Alex, RSVP'd
- Jen A, 5 people, RSVP'd

CORRECT ANSWER:
15
\end{Verbatim}
\end{qa}
\begin{wa}[Devstral-2-123B Response to Task \colorref{task:72:question} - Incorrect]
\begin{Verbatim}
To determine the least number of meals needed for the birthday party, we'll count the number of people who have RSVP'd based on the provided information:

1. **Sarah's family**: 5 people
2. **Jen's family**: 3 people
3. **Alex**: 1 person
4. **Jen A's group**: 5 people

**Total number of people**:
\[ 5 + 3 + 1 + 5 = 14 \]

Therefore, the least number of meals you should order is:

\[
\boxed{14}
\]
\end{Verbatim}
\end{wa}


\begin{qa}[Task \colorref{task:90:question}]
\phantomsection\label{task:90:question}
\begin{Verbatim}
QUESTION:
User: Play any top 10 hit song from Michelle that I have not played.

List of Michelle's music where she has been the main singer (sorted by view count):

1. Sapphire Dreams - 234,567,890 views
2. Silver Waves - 123,456,789 views
3. Aurora Nights (Top 3 Hit Remix Version) - 91.9 million views
4. Aurora Nights - 91.2 million views
5. Electric Storm - 89 million views
6. Midnight Echoes - 45,678,234 views
7. Diamond Rain - 34M views
8. Crystal Dreams - 12.5M views
9. Ember Glow - 9.9 million views
10. Happy Bird - 9.01 million views
11. Cosmic Dance - 7,890,123 views
12. Happy Soul - 5.671M views
13. Thunder Soul - 5.6M views
14. Starfall Symphony - 3,456,789 views
15. Moonlight Serenade - 0.89 million views
16. Ocean Whispers - 0.53 million views
17. Velvet Sky - 456.7K views
18. Neon Pulse - 234K views
19. Shadow Light - 923 thousand views
20. Quantum Hearts - 9.11 million views
21. Prism Break - 12,345 views

The songs I have played:

1. Crystal Dreams
2. Silver Waves
3. Midnight Echoes
4. Aurora Nights (remix)
5. Sapphire Dreams
6. Prism Break
7. Ember Glow
8. Diamond Rain
9. Electric Storm
10. Aurora Nights

CORRECT ANSWER:
Quantum Hearts
\end{Verbatim}
\end{qa}
\begin{wa}[GPT-OSS-120B Response to Task \colorref{task:90:question} - Incorrect]
\VerbatimInput[
  breaklines,
  breakanywhere,
  fontsize=\small]{open_source_models/openai_gpt-oss-120b/task_90_grammar_fixed/wrong/response_0.txt}
\end{wa}

%% file: main.bbl
\begin{thebibliography}{33}
\providecommand{\natexlab}[1]{#1}
\providecommand{\url}[1]{\texttt{#1}}
\expandafter\ifx\csname urlstyle\endcsname\relax
  \providecommand{\doi}[1]{doi: #1}\else
  \providecommand{\doi}{doi: \begingroup \urlstyle{rm}\Url}\fi

\bibitem[Agarwal et~al.(2025)Agarwal, Ahmad, Ai, Altman, Applebaum, Arbus, Arora, Bai, Baker, Bao, et~al.]{agarwal2025gpt}
Sandhini Agarwal, Lama Ahmad, Jason Ai, Sam Altman, Andy Applebaum, Edwin Arbus, Rahul~K Arora, Yu~Bai, Bowen Baker, Haiming Bao, et~al.
\newblock gpt-oss-120b \& gpt-oss-20b model card.
\newblock \emph{arXiv preprint arXiv:2508.10925}, 2025.

\bibitem[{Anthropic}(2025)]{anthropic2025claude4}
{Anthropic}.
\newblock {Claude 4 Opus and Claude 4 Sonnet}.
\newblock \url{https://www.anthropic.com/news/claude-4}, 2025.

\bibitem[Barbero et~al.(2024)Barbero, Banino, Kapturowski, Kumaran, Ara{\'u}jo, Vitvitskyi, Pascanu, and Veli{\v{c}}kovi{\'c}]{barbero2024transformers}
Federico Barbero, Andrea Banino, Steven Kapturowski, Dharshan Kumaran, Jo{\~a}o~G Ara{\'u}jo, Alex Vitvitskyi, Razvan Pascanu, and Petar Veli{\v{c}}kovi{\'c}.
\newblock Transformers need glasses! information over-squashing in language tasks.
\newblock \emph{Advances in Neural Information Processing Systems}, 37:\penalty0 98111--98142, 2024.

\bibitem[Dziri et~al.(2023)Dziri, Lu, Sclar, Li, Jiang, Lin, Welleck, West, Bhagavatula, Le~Bras, et~al.]{dziri2023faith}
Nouha Dziri, Ximing Lu, Melanie Sclar, Xiang~Lorraine Li, Liwei Jiang, Bill~Yuchen Lin, Sean Welleck, Peter West, Chandra Bhagavatula, Ronan Le~Bras, et~al.
\newblock Faith and fate: Limits of transformers on compositionality.
\newblock \emph{Advances in Neural Information Processing Systems}, 36:\penalty0 70293--70332, 2023.

\bibitem[{Google DeepMind}(2025)]{deepmind2025imogold}
{Google DeepMind}.
\newblock Advanced version of gemini with deep think officially achieves gold-medal standard at the international mathematical olympiad.
\newblock \url{https://deepmind.google/blog/advanced-version-of-gemini-with-deep-think-officially-achieves-gold-medal-standard-at-the-international-mathematical-olympiad/}, 2025.

\bibitem[Han et~al.(2024)Han, Schoelkopf, Zhao, Qi, Riddell, Zhou, Coady, Peng, Qiao, Benson, et~al.]{han2024folio}
Simeng Han, Hailey Schoelkopf, Yilun Zhao, Zhenting Qi, Martin Riddell, Wenfei Zhou, James Coady, David Peng, Yujie Qiao, Luke Benson, et~al.
\newblock Folio: Natural language reasoning with first-order logic.
\newblock In \emph{Proceedings of the 2024 Conference on Empirical Methods in Natural Language Processing}, pages 22017--22031, 2024.

\bibitem[Jiang et~al.(2024)Jiang, Xie, Hao, Wang, Mallick, Su, Taylor, and Roth]{jiang2024peek}
Bowen Jiang, Yangxinyu Xie, Zhuoqun Hao, Xiaomeng Wang, Tanwi Mallick, Weijie~J Su, Camillo~J Taylor, and Dan Roth.
\newblock A peek into token bias: Large language models are not yet genuine reasoners.
\newblock \emph{arXiv preprint arXiv:2406.11050}, 2024.

\bibitem[Liu et~al.(2024)Liu, Lin, Hewitt, Paranjape, Bevilacqua, Petroni, and Liang]{liu2024lost}
Nelson~F Liu, Kevin Lin, John Hewitt, Ashwin Paranjape, Michele Bevilacqua, Fabio Petroni, and Percy Liang.
\newblock Lost in the middle: How language models use long contexts.
\newblock \emph{Transactions of the Association for Computational Linguistics}, 12:\penalty0 157--173, 2024.

\bibitem[Malek et~al.(2025)Malek, Ge, Lazic, Jin, Gy{\"o}rgy, and Szepesv{\'a}ri]{malek2025frontier}
Alan Malek, Jiawei Ge, Nevena Lazic, Chi Jin, Andr{\'a}s Gy{\"o}rgy, and Csaba Szepesv{\'a}ri.
\newblock Frontier llms still struggle with simple reasoning tasks.
\newblock \emph{arXiv preprint arXiv:2507.07313}, 2025.

\bibitem[McCoy et~al.(2024)McCoy, Yao, Friedman, Hardy, and Griffiths]{mccoy2024embers}
R~Thomas McCoy, Shunyu Yao, Dan Friedman, Mathew~D Hardy, and Thomas~L Griffiths.
\newblock Embers of autoregression show how large language models are shaped by the problem they are trained to solve.
\newblock \emph{Proceedings of the National Academy of Sciences}, 121\penalty0 (41):\penalty0 e2322420121, 2024.

\bibitem[{MiniMax}(2025)]{minimax2025m2}
{MiniMax}.
\newblock Minimax m2 \& agent: Ingenious in simplicity.
\newblock \url{https://www.minimax.io/news/minimax-m2}, 2025.

\bibitem[Mirzadeh et~al.(2024)Mirzadeh, Alizadeh, Shahrokhi, Tuzel, Bengio, and Farajtabar]{mirzadeh2024gsm}
Iman Mirzadeh, Keivan Alizadeh, Hooman Shahrokhi, Oncel Tuzel, Samy Bengio, and Mehrdad Farajtabar.
\newblock Gsm-symbolic: Understanding the limitations of mathematical reasoning in large language models.
\newblock \emph{arXiv preprint arXiv:2410.05229}, 2024.

\bibitem[{Mistral AI}(2025)]{mistral2025devstral2}
{Mistral AI}.
\newblock Devstral 2 and {Mistral Vibe CLI}.
\newblock \url{https://mistral.ai/news/devstral-2-vibe-cli}, December 2025.

\bibitem[Nezhurina et~al.(2024)Nezhurina, Cipolina-Kun, Cherti, and Jitsev]{nezhurina2024alice}
Marianna Nezhurina, Lucia Cipolina-Kun, Mehdi Cherti, and Jenia Jitsev.
\newblock Alice in wonderland: Simple tasks showing complete reasoning breakdown in state-of-the-art large language models.
\newblock \emph{arXiv preprint arXiv:2406.02061}, 2024.

\bibitem[Opedal et~al.(2024)Opedal, Stolfo, Shirakami, Jiao, Cotterell, Sch{\"o}lkopf, Saparov, and Sachan]{opedal2024language}
Andreas Opedal, Alessandro Stolfo, Haruki Shirakami, Ying Jiao, Ryan Cotterell, Bernhard Sch{\"o}lkopf, Abulhair Saparov, and Mrinmaya Sachan.
\newblock Do language models exhibit the same cognitive biases in problem solving as human learners?
\newblock In \emph{Proceedings of the 41st International Conference on Machine Learning}, pages 38762--38778, 2024.

\bibitem[Opedal et~al.(2025)Opedal, Shirakami, Sch{\"o}lkopf, Saparov, and Sachan]{opedal2025mathgap}
Andreas Opedal, Haruki Shirakami, Bernhard Sch{\"o}lkopf, Abulhair Saparov, and Mrinmaya Sachan.
\newblock Mathgap: Out-of-distribution evaluation on problems with arbitrarily complex proofs.
\newblock In \emph{The Thirteenth International Conference on Learning Representations}, 2025.

\bibitem[{OpenAI}(2025{\natexlab{a}})]{openai2025gpt5}
{OpenAI}.
\newblock {GPT-5}.
\newblock \url{https://openai.com/index/introducing-gpt-5/}, 2025{\natexlab{a}}.

\bibitem[{OpenAI}(2025{\natexlab{b}})]{openai2025o3}
{OpenAI}.
\newblock {o3 and o4-mini}.
\newblock \url{https://openai.com/index/introducing-o3-and-o4-mini/}, 2025{\natexlab{b}}.

\bibitem[Ouellette et~al.(2023)Ouellette, Pfister, and Jud]{ouellette2023counting}
Simon Ouellette, Rolf Pfister, and Hansueli Jud.
\newblock Counting and algorithmic generalization with transformers.
\newblock \emph{arXiv preprint arXiv:2310.08661}, 2023.

\bibitem[Parmar et~al.(2024)Parmar, Patel, Varshney, Nakamura, Luo, Mashetty, Mitra, and Baral]{parmar2024logicbench}
Mihir Parmar, Nisarg Patel, Neeraj Varshney, Mutsumi Nakamura, Man Luo, Santosh Mashetty, Arindam Mitra, and Chitta Baral.
\newblock Logicbench: Towards systematic evaluation of logical reasoning ability of large language models.
\newblock In \emph{Proceedings of the 62nd Annual Meeting of the Association for Computational Linguistics (Volume 1: Long Papers)}, pages 13679--13707, 2024.

\bibitem[Shi et~al.(2023)Shi, Chen, Misra, Scales, Dohan, Chi, Sch{\"a}rli, and Zhou]{shi2023large}
Freda Shi, Xinyun Chen, Kanishka Misra, Nathan Scales, David Dohan, Ed~H Chi, Nathanael Sch{\"a}rli, and Denny Zhou.
\newblock Large language models can be easily distracted by irrelevant context.
\newblock In \emph{Proceedings of the 40th International Conference on Machine Learning}, pages 31210--31227. PMLR, 2023.

\bibitem[Shojaee et~al.(2025)Shojaee, Mirzadeh, Alizadeh, Horton, Bengio, and Farajtabar]{shojaee2025illusion}
Parshin Shojaee, Iman Mirzadeh, Keivan Alizadeh, Maxwell Horton, Samy Bengio, and Mehrdad Farajtabar.
\newblock The illusion of thinking: Understanding the strengths and limitations of reasoning models via the lens of problem complexity.
\newblock \emph{arXiv preprint arXiv:2506.06941}, 2025.

\bibitem[Valmeekam et~al.(2023)Valmeekam, Marquez, Olmo, Sreedharan, and Kambhampati]{valmeekam2023planbench}
Karthik Valmeekam, Matthew Marquez, Alberto Olmo, Sarath Sreedharan, and Subbarao Kambhampati.
\newblock Planbench: An extensible benchmark for evaluating large language models on planning and reasoning about change.
\newblock In \emph{Advances in Neural Information Processing Systems}, volume~36, 2023.

\bibitem[Valmeekam et~al.(2024)Valmeekam, Stechly, and Kambhampati]{valmeekam2024llms}
Karthik Valmeekam, Kaya Stechly, and Subbarao Kambhampati.
\newblock Llms still can't plan; can lrms? a preliminary evaluation of openai's o1 on planbench.
\newblock \emph{arXiv preprint arXiv:2409.13373}, 2024.

\bibitem[Williams and Huckle(2024)]{williams2024easy}
Sean Williams and James Huckle.
\newblock Easy problems that llms get wrong.
\newblock \emph{arXiv preprint arXiv:2405.19616}, 2024.

\bibitem[Xie et~al.(2024)Xie, Zhang, Chen, Zhu, Lou, Tian, Xiao, and Su]{xie2024travelplanner}
Jian Xie, Kai Zhang, Jiangjie Chen, Tinghui Zhu, Renze Lou, Yuandong Tian, Yanghua Xiao, and Yu~Su.
\newblock Travelplanner: A benchmark for real-world planning with language agents.
\newblock \emph{arXiv preprint arXiv:2402.01622}, 2024.

\bibitem[Xu et~al.(2025)Xu, Xiao, Chao, Huang, Yang, and Wang]{xu2025can}
Xin Xu, Tong Xiao, Zitong Chao, Zhenya Huang, Can Yang, and Yang Wang.
\newblock Can {LLM}s solve longer math word problems better?
\newblock In \emph{The Thirteenth International Conference on Learning Representations}, 2025.
\newblock URL \url{https://openreview.net/forum?id=C9ju8QQSCv}.

\bibitem[Yang et~al.(2025)Yang, Li, Yang, Zhang, Hui, Zheng, Yu, Gao, Huang, Lv, et~al.]{yang2025qwen3}
An~Yang, Anfeng Li, Baosong Yang, Beichen Zhang, Binyuan Hui, Bo~Zheng, Bowen Yu, Chang Gao, Chengen Huang, Chenxu Lv, et~al.
\newblock Qwen3 technical report.
\newblock \emph{arXiv preprint arXiv:2505.09388}, 2025.

\bibitem[Yang et~al.(2023)Yang, Xiong, Payani, Shareghi, and Fekri]{yang2023harnessing}
Yuan Yang, Siheng Xiong, Ali Payani, Ehsan Shareghi, and Faramarz Fekri.
\newblock Harnessing the power of large language models for natural language to first-order logic translation.
\newblock \emph{arXiv preprint arXiv:2305.15541}, 2023.

\bibitem[Yehudai et~al.(2024)Yehudai, Kaplan, Ghandeharioun, Geva, and Globerson]{yehudai2024can}
Gilad Yehudai, Haim Kaplan, Asma Ghandeharioun, Mor Geva, and Amir Globerson.
\newblock When can transformers count to n?
\newblock \emph{arXiv preprint arXiv:2407.15160}, 2024.

\bibitem[{Z.ai}(2025)]{zai2025glm47}
{Z.ai}.
\newblock Glm-4.7: Advancing the coding capability.
\newblock \url{https://z.ai/blog/glm-4.7}, December 2025.

\bibitem[Zeng et~al.(2025)Zeng, Lv, Zheng, Hou, Chen, Xie, Wang, Yin, Zeng, Zhang, et~al.]{zeng2025glm}
Aohan Zeng, Xin Lv, Qinkai Zheng, Zhenyu Hou, Bin Chen, Chengxing Xie, Cunxiang Wang, Da~Yin, Hao Zeng, Jiajie Zhang, et~al.
\newblock Glm-4.5: Agentic, reasoning, and coding (arc) foundation models.
\newblock \emph{arXiv preprint arXiv:2508.06471}, 2025.

\bibitem[Zhang et~al.(2022)Zhang, Li, Meng, Chang, and Broeck]{zhang2022paradox}
Honghua Zhang, Liunian~Harold Li, Tao Meng, Kai-Wei Chang, and Guy Van~den Broeck.
\newblock On the paradox of learning to reason from data.
\newblock \emph{arXiv preprint arXiv:2205.11502}, 2022.

\end{thebibliography}
